%% file: main.tex
\documentclass[preprint,10pt,authoryear]{elsarticle}

\usepackage[margin=2.5cm]{geometry}

\usepackage{amssymb}
\usepackage{amsmath}

\usepackage{soul}
\usepackage{xcolor}
\sethlcolor{yellow}

\usepackage{hyperref}

\usepackage{caption}
\DeclareCaptionType{prompt}[Prompt][List of Prompts]

\usepackage{enumitem} 

\usepackage{xcolor} 
\usepackage[most]{tcolorbox}
\usepackage{listings}
\usepackage{makecell} 

\usepackage{lineno}

\journal{Accident Analysis \& Prevention}

\begin{document}

\begin{frontmatter}



\title{Near-Miss Detection Verification with Retrieval-Augmented Vision Language Models\textsuperscript{$\star$}}
\tnotetext[t1]{An earlier version of this work will be presented at the 106th Annual Meeting of the Transportation Research Board, Washington, DC, January 2027.}


\author[UW]{Soheil Keshavarz} 

\author[LHS]{Brian Yang}


\author[MIC]{Bart G. Treece} 

\author[UW]{Xuegang (Jeff) Ban\corref{corresponding}} 
\ead{banx@uw.edu}

\affiliation[UW]{organization={Department of Civil and Environmental Engineering},
            addressline={University of Washington}, 
            city={Seattle},
            postcode={98195}, 
            state={WA},
            country={United States}}
\cortext[corresponding]{Corresponding author}

\affiliation[LHS]{organization={Lincoln High School},
                    city={Seattle},
                    postcode={98103},
                    state={WA},
                    country={United States}
                    }

\affiliation[MIC]{organization={Mobility Innovation Center},
                    addressline={University of Washington},
                    city={Seattle},
                    postcode={98195},
                    state={WA},
                    country={United States}
                    }
\begin{abstract}
\input{sections/abstract}

\end{abstract}








\end{frontmatter}


\section{Introduction}
\label{sec:intro}
\input{sections/introduction}

\section{Literature review}
\label{sec:litreview}
\input{sections/literature}
\section{Dataset}
\label{sec:dataset}
\input{sections/dataset}

\section{Methodology}
\label{sec:method}
\input{sections/method}

\section{Experiment setup}
\label{sec:experiments}

\input{sections/experiments}

\section{Results}
\label{sec:results}
\input{sections/results_retrieval}
\input{sections/results_inference}


\section{Discussion}
\label{sec:discussion}
\input{sections/discussion}

\section{Conclusion}
\label{sec:conclusion}

\input{sections/conclusion}

\input{sections/acknowledgements}


\bibliographystyle{elsarticle-harv} 
\bibliography{references,manual_references}  

\newpage

\appendix
\section{Prompts}
\label{sec:appA}
\input{sections/appendix_prompts}

\clearpage
\section{Supplementary results}
\label{sec:appB}
\input{sections/appendix_results}





\end{document}

%% file: sections/abstract.tex
Infrastructure-mounted video analytics systems flag traffic conflicts using surrogate safety measures (SSMs), which lack the scene context needed to separate genuine near-misses from false alarms. Verification requires trained reviewers and does not scale to continuous monitoring.
This paper proposes a retrieval-augmented, human-in-the-loop near-miss verification framework that combines \emph{(i)} a set of previously reviewed events, \emph{(ii)} an exemplar retriever that selects comparable reviewed events for few-shot prompting of vision-language models (VLMs), and \emph{(iii)} an ensemble of three VLMs and a rule-based model to make more reliable near-miss identification and identify events that need human review.
The study uses 300 conflicts detected at a Seattle intersection and reviewed by a trained panel, with 100 events held out to test the framework.
The retriever combines video, metadata, and kinematic representations through tunable weights.
Retrieved exemplars close roughly two-thirds of the gap between random selection and the best available exemplars, and improve classification performance and agreement with the panel over zero-shot prompting and random exemplars for every VLM tested.
The proposed framework reaches 0.80 and 0.83 for recall and F1, respectively, with 84\% of events handled by automated verification.

%% file: sections/introduction.tex
Transportation agencies have historically relied on crash records to identify hazardous locations and implement safety countermeasures. However, crashes are extremely rare, limiting agencies' ability to proactively diagnose safety problems. This motivates the collection and analysis of less severe but more frequent safety-critical events, such as traffic conflicts and near-misses.  
There is no universal definition of traffic conflict or near-miss \citep{meng_roco_2023}, and they are sometimes used interchangeably.
Here we adopt the multi-level structure of traffic user interactions in Hydén's safety pyramid \citep{hyden_development_1987} and separate near-miss from conflict. Hereafter in this paper, a traffic conflict is defined as an interaction in which road users are at risk of collision \citep{amundsen_proceedings_1977}, while a near-miss is a severe conflict with a high likelihood of collision and potentially serious consequences \citep{yastremska-kravchenko_what_2022}.
Collecting near-misses offers additional opportunities for proactive safety assessment rather than solely relying on crash records, but this substitution only holds if the near-miss record is trustworthy.
Reliable near-miss data enables safety analysis such as site ranking,
heatmap generation, behavior-pattern analysis, countermeasure selection, and
before-after studies.

\begin{figure}
    \centering
    \includegraphics[width=\linewidth]{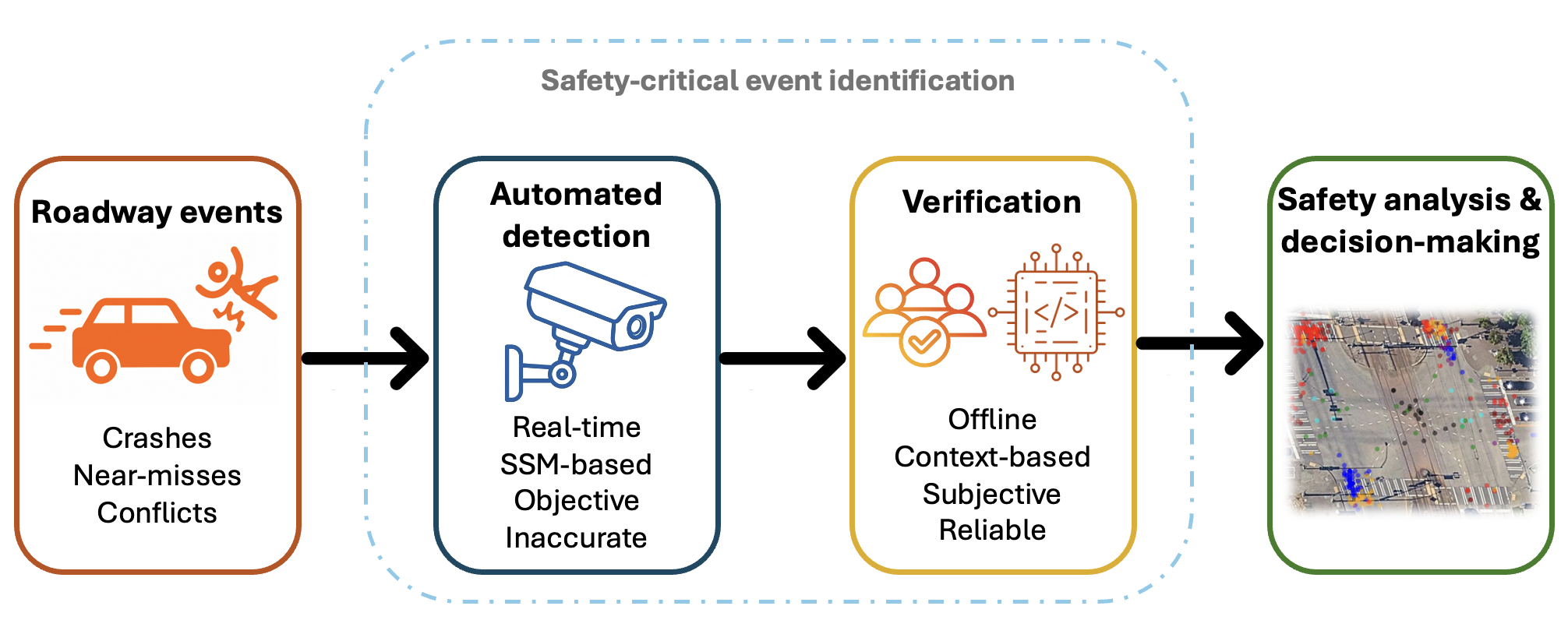}
    \caption{From event detection to actionable safety analysis. Substituting crash records with more frequent critical-safety events allows for proactive traffic safety improvements. A manual or automatic verification process ensures the quality of collected data to support reliable safety analysis. }
    \label{fig:pipeline}
\end{figure}

The growing deployment of artificial intelligence (AI)-enabled, infrastructure-mounted video analytics systems has made continuous and large-scale traffic monitoring technically feasible. In practice, these systems use computer vision methods, such as object detection and tracking, to calculate surrogate safety measures (SSMs) that quantify characteristics of an interaction, including temporal or spatial proximity. This enables such systems to identify safety-critical events
based on predefined SSM thresholds \citep{wang_review_2021, Abdel-Aty_Wang_Zheng_Abdelraouf_2023}. 
Although SSMs are useful for screening candidate events and identifying traffic conflicts, they capture only limited aspects of an interaction and lack the contextual, comprehensive scene understanding needed to determine whether it is critical enough to be a near-miss \citep{zheng_modeling_2021, arun_systematic_2021}. 
Near-miss identification therefore remains a judgment-based process requiring expert, scene-level analysis \citep{hankey_description_2016, sengupta_evaluating_2024}. Rather than a single end-to-end task, it separates into two steps, as shown in Fig.~\ref{fig:pipeline}: \emph{detection} of candidate events by real-time SSM-based systems, followed by \emph{verification} through a structured process. 
Before these systems can support safety decisions at scale beyond pilot deployments, transparent procedures are needed to address two operational questions: \emph{(i)} how to reliably and accurately identify near-misses that are aligned with agency definitions and expectations, and \emph{(ii)} how to \textbf{continuously} verify and use the collected data to analyze and improve the road network \textbf{at scale}.

In our previous work (section~\ref{sec:panel_method}, \cite{keshavarz_panelMethod_2026}), we addressed the first question by synthesizing near-miss terminology and key risk factors, including proximity, trajectory overlap, speed, road-user involvement, evasive action, awareness and control, traffic violations, scene complexity, and environmental conditions. We also presented a structured, panel-based procedure for generating ground-truth labels through reviewer training, independent severity scoring, consensus building, and false-positive and false-negative assessment. This method reduces bias and subjectivity in data collection, is well suited for system evaluation, and can provide practical recommendations to agencies and vendors. However, reviewing every event by multiple trained reviewers is time- and resource-intensive and cannot keep pace with continuous, large-scale monitoring. This leads to the second question that remains open and is the subject of this work.

This paper proposes a scalable, retrieval-augmented, and vision-language model (VLM)-based verification module that replicates a panel of trained reviewers by approximating its risk-factor assessments, event descriptions, and severity judgments. 
The aim is to reduce manual review while still producing reliable near-miss data for proactive safety analysis. 
Large language models (LLMs) and VLMs have been applied to traffic safety analysis over the last few years, but this study differs from earlier works in several ways. 
First, it treats automated near-miss verification as a task in its own right, whereas earlier work applies these computationally expensive models to raw video for detection. This is a direct response to the agenda raised by \citet{wang_vision-language_2026}, who suggest physics-first architectures for event-level safety understanding in which SSM-driven candidate selection is followed by VLM-based semantic interpretation. 
Second, it is one of few studies to use footage from roadside cameras recorded for traffic monitoring, rather than dashcam video recorded for vehicle control. 
Third, the VLMs are grounded with exemplars retrieved for each query, as opposed to fixed or randomly drawn ones, which keeps their judgments aligned with human reviewed precedents and limits hallucination. 
Fourth, it acknowledges the inherent ambiguity and subjectivity in near-miss identification and presents an uncertainty-aware human-in-the-loop verification framework.

In particular, the contributions of this paper are as follows.
\begin{itemize}
    \item We frame near-miss verification as a problem distinct from detection and propose a three-part framework: a modest database of events reviewed by human experts, a retriever that supplies comparable reviewed events for any new detection, and an assessment module that issues a verdict and escalates the events it cannot settle. 
    \item We propose a multimodal exemplar retriever that finds events comparable to a query from a previously reviewed pool. The retriever uses video, structured event metadata, and physical SSMs, all outputs of the SSM-based detection system, and combines them with weights tuned against human labels. 
    \item We introduce an ensemble model of VLMs, each prompted with the retrieved exemplars and their expert-assigned labels, to verify every event by majority vote and escalates contested events to a human reviewer. 
\end{itemize}
The proposed framework can complement existing SSM-based monitoring systems and enable agencies and vendors to distinguish genuine critical events from false positives without a labor-intensive full manual review. The main contribution is the three-part structure rather than any one of the designs. A user can adopt it as a plug-in module that leaves deployed instruments unchanged, and can also substitute the versions described here with their own review protocol, retrieval function, or assessment model.

The remainder of this paper is organized as follows. Section~\ref{sec:litreview} reviews the related literature. Section~\ref{sec:dataset} describes the dataset, on which the three-part methodology introduced in Section~\ref{sec:method} is then built. Section~\ref{sec:experiments} explains the experimental setup, and Section 6 reports the retrieval tuning and conflict assessment results. Section~\ref{sec:discussion} discusses the findings, limitations, and directions for future work, and Section~\ref{sec:conclusion} concludes the paper.

%% file: sections/literature.tex
\subsection{Near-miss identification}
\label{sec:nearmiss_definition}
SSMs have been extensively used in the literature to objectively detect conflicts by quantifying the proximity of an interaction to a crash and the intensity of evasive actions \citep{zheng_modeling_2021}. Several SSMs have been proposed to measure different aspects of a conflict, with a thorough review provided by \citet{wang_review_2021}. In practice, most systems utilize post-encroachment time (PET) and/or time to collision (TTC) to quantify proximity and detect conflicts \citep{arun_systematic_2021}. PET is the time difference between the time the first user leaves the conflict point and the actual arrival time of the second user to that point \citep{allen_analysis_1978}. TTC is defined as the time required for two vehicles to collide if they continue at their present speeds and on the same path \citep{hayward_near-miss_1972}.

Solely relying on SSM-based models cannot reliably identify near-miss events. They mostly quantify spatiotemporal proximity and overlook more nuanced aspects of conflict severity, resulting in \textit{unobserved heterogeneity} that leads to erroneous inferences \citep{zheng_modeling_2021}. 
Unobserved factors include characteristics of humans, vehicles, roads, and traffic that determine the likelihood of traffic conflicts 
and vary from microscopic factors such as unique characteristics of each intersection or non-compliance behavior of individuals, 
to macroscopic factors, such as differences in demographic and socioeconomic status among observation regions \citep{zheng_modeling_2021, Nikolaou_Ziakopoulos_Yannis_2023, Patel_Hosseini_Jalayer_2023}. 
This is verified by \citet{arun_systematic_2021}, who show that SSM thresholds vary by traffic environment. They also note that there is a lack of suitable conflict measures for vulnerable road users (VRUs), and \citet{Nikolaou_Ziakopoulos_Yannis_2023} further indicate exploiting SSMs for VRU safety as a research gap. 
The shortcomings of SSMs necessitate a need for context-aware risk assessment approaches to identify safety-critical events through a scene-level analysis. 

Over the last decade, advances in deep-learning-based computer vision have enabled automated, large-scale, and real-time vehicle detection, tracking, and conflict analysis, primarily using object detection models such as YOLO \citep{redmon_you_2016} and its variants together with multi-object tracking algorithms \citep{Patel_Hosseini_Jalayer_2023}. 
Coupled with camera calibration, these models yield the road user trajectories from which SSMs are computed, both in research and in practice \citep{Abdel-Aty_Wang_Zheng_Abdelraouf_2023, arun_leading_2023}.
However, limitations of SSMs make SSM-based near-miss data collection labor-intensive, often requiring substantial post-processing and manual review. Consequently, validated conflicts are typically collected or sampled over relatively short observation periods, from several hours or days, and then used to estimate safety level over longer periods
\citep{zheng_modeling_2021, sengupta_evaluating_2024}.

Ultimately, near-miss verification of an event relies on manual scene-level engineering judgment and observers’ perception of severity level, influenced by factors such as proximity, intensity of evasive actions, the consequence of a potential collision (injury risk), and the awareness of road users  \citep{sengupta_evaluating_2024,zheng_modeling_2021}.
This inherent subjectivity in near-miss identification leads to possible reliability issues such as intra- and inter-observer variation \citep{chin_measurement_1997}. As a result, clear definitions and proper trainings are needed for observers, who typically need to have some transportation engineering background \citep{sengupta_evaluating_2024} or go through a continuous quality control process under direct supervision during data collection \citep{hankey_description_2016}. 
Justifying this effort, \citet{yastremska-kravchenko_what_2022} argue that human judgments about the severity of traffic interactions are more consistent and reliable than often assumed and “cannot be counter-intuitive by their nature”, indicating that observer-based data collection can provide the right kind of ground truth.

More recently, VLMs have shown promise in understanding video context through their reasoning capabilities. However, their performance on quantitative and physical reasoning remains below human baselines, and they rely substantially on prior world knowledge rather than on measurement from the video \citep{puyin_quantiphy_2025}.
Purpose-built, real-time, calibrated detection and tracking pipelines therefore remain the de facto standard for SSM extraction. 
As discussed above, however, SSMs alone cannot separate genuine near-misses from lower-risk conflicts, leaving manual scene-level review as a required verification step prior to conducting insightful safety analysis. Such laborious tasks cannot scale from limited studies to continuous, 24/7 data collection. This motivates the question this paper investigates: whether the reasoning capabilities of VLMs can approximate the manual verification step and coupled with state-of-the-practice SSM extraction systems (Fig.~\ref{fig:pipeline}), support a scalable near-miss identification and traffic safety monitoring pipeline.

\subsection{VLMs for traffic safety assessment}

LLMs have recently been applied to transportation safety using textual sources, including crash narratives drawn from social media \citep{jaradat_multitask_2024} and structured crash records \citep{zhao_safetraffic_2025}. 
VLMs extend this line of work to video, mostly for in-vehicle videos rather than roadside videos.
For example, \citet{Jaradat2025} use a frame-level CNN and an event-level CNN–LSTM to classify crowdsourced dashcam videos as crash, near-miss, or non-crash, and ScVLM \citep{shi_scvlm_2025} uses supervised and contrastive learning to classify event type and conflict type in SHRP 2 naturalistic driving videos.
Both studies use language models to extract features and generate event narratives.
\citet{abu_tami_using_2024} assess risk and recommend an action from dashcam clips through multi-task question answering, and DRPVLM fuses visual features with in-vehicle sensor trajectories for short-horizon risk prediction \citep{wang_drpvlm_2026}. Other examples range from training-free post hoc reasoning \citep{yao_ifinder_2025} to post-trained collision and near-collision recognition \citep{bhat_vlm-autodrive_2026}.
These studies take the ego vehicle’s perspective. A dashcam captures one party’s partial view of an interaction, and a near-miss is defined as a situation requiring a rapid evasive maneuver to avoid a crash \citep{hankey_description_2016}. Safety assessment (such as near-misses) from roadside monitoring provides a more complete view of the site, including all involved users, the lane and signal configuration, and lower-risk interactions that remain informative even when no evasive action was necessary. Near-miss verification in that setting is also more complex than near-miss classification from in-vehicle videos.

Work aimed directly at infrastructure-mounted monitoring is comparatively rare. AccidentGPT \citep{wang_accidentgpt_2023} is a partial exception, combining collaborative perception across vehicle and roadside sensors with language model reasoning to serve autonomous vehicles, human drivers, and traffic management agencies. 
SeeUnsafe \citep{zhang_when_2025} frames the problem as continuous analysis of traffic camera footage across a road network. It uses zero-shot off-the-shelf multimodal LLMs to classify and describe each video of the Toyota Woven Traffic Safety (WTS) dataset \citep{kong_wts_2024} as normal activity, near-miss, or collision, and to identify the involved road users.

Recent work adds physical grounding to the VLM setting. 
\citet{ding_inter-3d_2026} introduce a roadside benchmark for 3D spatiotemporally grounded VQA at a single intersection, and their experiments show the value of explicit LiDAR geometry, particularly for grounded spatial and numerical reasoning.
On the vehicle side, NuRisk asks for a risk level for each surrounding agent relative to the ego vehicle, over bird’s-eye-view renderings \citep{gao2026nuriskvisualquestionanswering}. Its labels are computed from time-to-collision and distance-to-collision, and supplying those quantities as text in the prompt substantially outperforms judging from the renderings alone. 
Results in both papers indicate that a VLM supplied with physical grounding outperforms one working without explicit physical measurements. 
Moreover, \citet{gan_case-based_2026} report that their end-to-end processing time, from dashcam input to maneuver recommendation, does not satisfy the real-time requirements of immediate evasive action. Overall, these results support the argument of \citet{wang_vision-language_2026} for coupling SSMs with VLMs in event-level safety understanding, with the VLM acting as a high-level semantic verifier layered on top of a real-time candidate event pipeline. This is also the design adopted in our study.

\subsection{Retrieval-augmented and few-Shot prompting}
\label{sec:RAG}
 In-context learning conditions a language model on task-related text without updating its parameters, using zero-shot prompts without examples or few-shot prompts with one or several labeled examples \citep{brown_language_2020}.
Which exemplars appear in context matters more than how many, as those close to the query outperform randomly chosen ones \citep{liu_what_2021, gan_case-based_2026}, and a correct reference can let a smaller model outperform a larger one \citep{krumdick2026free}.
Retrieval-Augmented Generation (RAG) extends this by fetching relevant external material at inference time and conditioning the model on it rather than on parametric knowledge alone \citep{lewis_retrieval-augmented_2021}.
Retrieval is attractive for near-miss verification, where expert-labeled data are scarce, proprietary models often cannot be fine-tuned, and data-use agreements may restrict third-party training.

In traffic safety, explicit retrieval remains uncommon,
  few-shot examples are typically fixed rather than selected for the query at hand \citep{abu_tami_using_2024,zhen_leveraging_2024,zhen_crashsage_2025,Jaradat2025}, and the gain over zero-shot prompting is not assured.
   \citet{Jaradat2025} report few-shot prompting performing worse than zero-shot
   and point to better exemplar diversity as future work.
Use of RAG pipelines in  traffic studies is very recent. 
\citet{gan_case-based_2026} retrieve similar prior scenarios for maneuver recommendation, and \citet{li_trafficrag_2026} retrieve regulations and past cases for liability analysis. 
Both convert the scene into a description with zero-shot prompting and compute similarity over text alone, which may propagate video understanding errors \citep{li_trafficrag_2026} and cannot carry physical variables such as speed and relative distance \citep{gan_case-based_2026}.
Multimodal retrieval over a generative VLM’s embeddings does not help, since those representations are dominated by textual semantics and can be outperformed by much smaller contrastive encoders \citep{feng2026retrieval}.
This implies that how the modalities are combined should be chosen for the task at hand, which argues for purpose-built multimodal retrieval, as in \citet{Kim_2026_WACV}, who use a motion encoder first for candidate selection before description matching.

The retriever proposed in this study combines visual, text, and kinematic embeddings under  weights tuned against a defined label error.
Because the weights are tuned rather than fixed, the modality balance can be recalibrated, if needed, with a different dataset format or a different notion of a comparable event.
As the results in Section~\ref{sec:results_assessment} indicate, VLMs are not reliable for expert-level zero-shot near-miss description, so the text block embeds upstream metadata rather than a generated caption.

\subsection{Ensemble design for domain-specific tasks}
\label{sec:ensemble_lit}

LLMs have limited alignment with experts in domain-specific tasks, with \citet{szymanski2024limitations} finding that LLMs agree with subject-matter experts only 60-68\% of the time in the dietetics and mental health domains and often overlook crucial errors flagged by experts.
LLMs can also have high disagreement among themselves when evaluating nuanced content, as found in \citet{vishnubhotla2026llm}.  
Disagreement can reflect perspectival variation across raters and be a signal to the model rather than rater noise \citep{basile-2021-disagreement, brunye_human_2026}.
An ensemble of models can be informative when its individual voters have independent errors \citep{he2026minoritysentineloverturnmajority}, and mixing model families matters more than simply adding more voters \citep{rao_leveraging_2026}. This helps avoid hallucination and confabulation consensus, where ensemble LLMs agree on the same false or fabricated answer \citep{yang2026auditingmultiagentllmreasoning}. 
 Using an ensemble of raters that do not fail in the same way, for example models built on different architectures and training material, is therefore beneficial to assess domain-specific tasks. It brings a broader perspective and reduces individual model bias, in the same way that a panel reduces individual bias in human annotation. 
 
Furthermore, near-miss verification can be considered a high-stakes task under the STEP-V framework proposed by \citet{brunye_human_2026}, who recommends using automated judges only to prescreen and flag cases for expert review in such tasks. For traffic safety applications specifically, \citet{wang_vision-language_2026} ask for a risk-gating and abstention module that routes uncertainties and disagreements to human review. In this regard, using an ensemble of models and monitoring agent disagreements naturally allows for measuring uncertainty to flag events for human escalation. In Section~\ref{sec:ensemble} we will explain our majority-voting-based aggregation rule which escalates tied events for further review, with future directions discussed in Section~\ref{sec:limitations}.

%% file: sections/dataset.tex

\begin{figure}[h]
\centering
\includegraphics[scale=0.4]{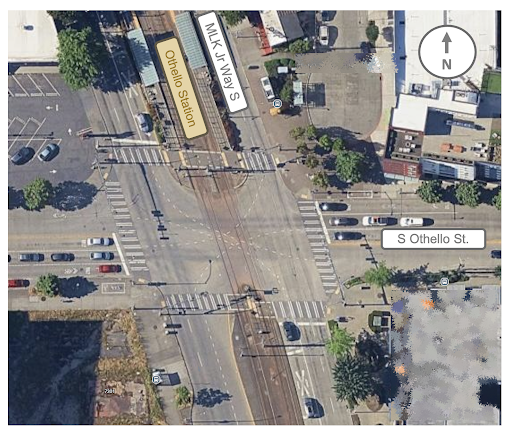}
\caption{Geometry of the MLK \& Othello intersection.}\label{fig:othello}
\end{figure}

We first explain the dataset used in this study, which is key to understanding the methodology presented in Section~\ref{sec:method}.
It comprises 300 real-world conflicts recorded in November 2025 at the Martin Luther King Jr Way (MLK) and South Othello St. intersection in Seattle (Fig.~\ref{fig:othello}).
 This intersection has a complex geometry, high multimodal traffic activity, and frequent interactions between vehicles and vulnerable road users (VRUs), particularly near the north leg of the intersection where pedestrians access the Othello light rail station.

These candidate conflicts are detected by an SSM-based video analytics system installed at the study site by an industry vendor. The deployment is done through two fisheye cameras in the opposing corners of the intersection. Each camera view is then converted into normal views for different parts of the intersection. 
The normal views are then fed into detection and tracking algorithms for safety-critical event detection. These events include crashes, near-misses, and other types of events that merit attention. 
The implemented system uses pre-defined SSM thresholds to identify near-misses. 
To keep consistency with our earlier definitions and discussion in Section~\ref{sec:nearmiss_definition}, we refer to the system’s SSM-based detections as conflicts or candidate near-misses, which need to be verified as true near-misses.

\begin{figure}[h]
\centering
\includegraphics[width=1\textwidth]{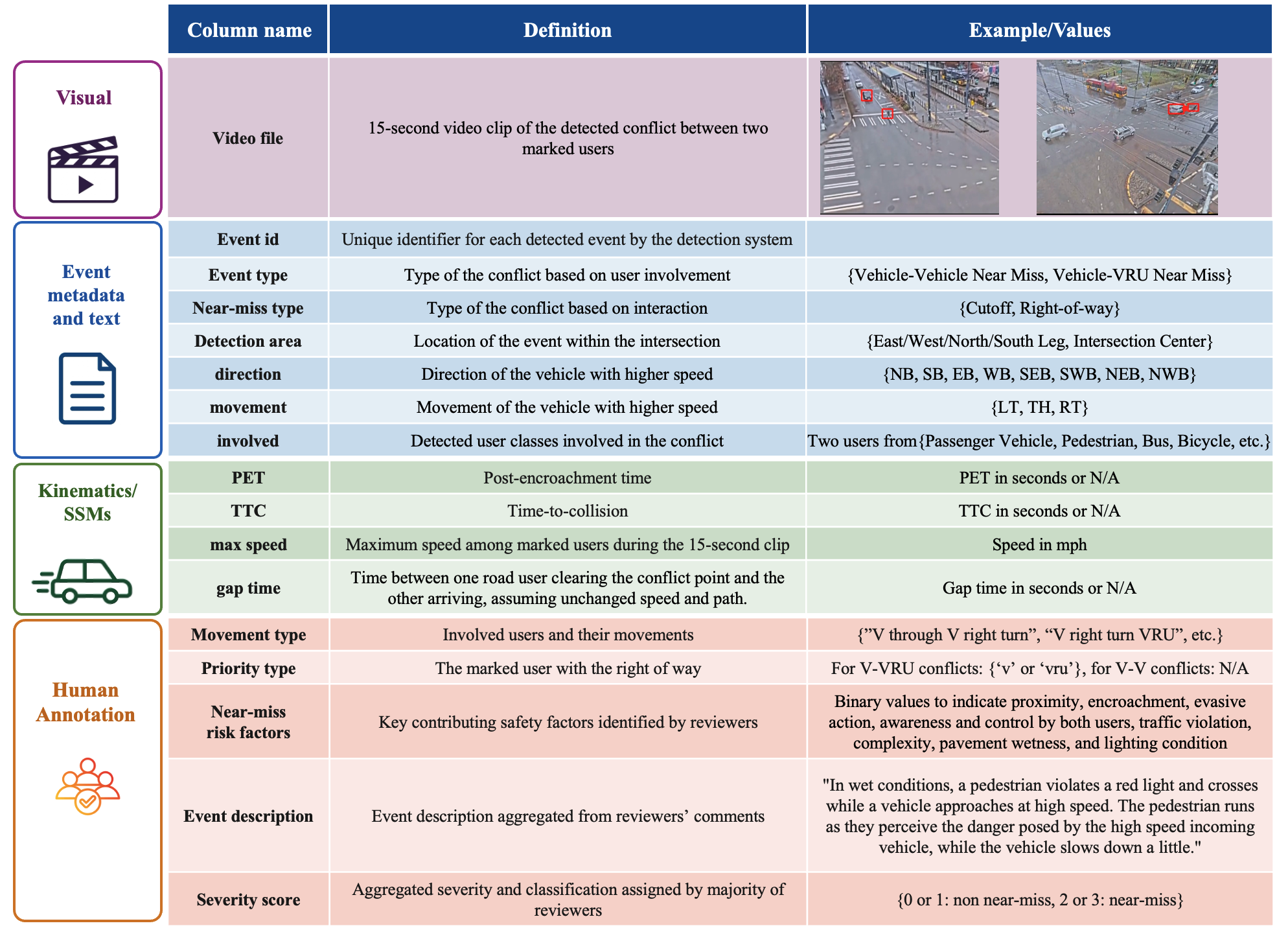}
\caption{Overview of data fields used in the dataset. The first three groups are outputs of the vendor’s video analytics system. Human-annotated near-miss safety factors are further described in Table~\ref{table:data description}.}\label{fig:dataOverview}
\end{figure}

Fig.~\ref{fig:dataOverview} summarizes the attributes available for each detected event.
The video analytics vendor supplies three groups: a 15-second video clip at 640 $\times$ 360 resolution, event metadata describing the conflict type, location, direction, and users involved, and kinematic measures including PET, TTC, maximum speed, and gap time. 
Together, these measurements and videos provide the scene-level context needed to assess whether a system-generated candidate represents a genuine near-miss. 
Human-evaluated attributes were then added, describing user involvement, right-of-way, scene safety features, an event description, and a final severity score and near-miss label.
Table~\ref{table:data description} provides more insights into human-generated labels, with the annotation method explained later in Section~\ref{sec:panel_method}.

\begin{table*}
\centering
\caption{Descriptions of the dataset human-annotated attributes. }
{\scriptsize
\setlength{\tabcolsep}{3pt}%
\renewcommand{\arraystretch}{1.5}%
\begin{tabular}{p{0.15\textwidth} p{0.42\textwidth} p{0.10\textwidth} p{0.30\textwidth}}
\hline
\centering\textbf{Attribute} & \centering\textbf{Description} & \centering\textbf{Data type} & \centering\textbf{Values (count)}\tabularnewline
\hline

\hline
movement type & The type and movements of the involved road users. & qualitative & \makecell[l]{V left turn-V left turn (14),\\ V left turn-VRU (27),\\
V right turn-V left turn (19), \\V right turn-VRU (74), \\V through-V left turn (6), \\V through-V right turn (53), \\V through-VRU (95), \\VRU mid intersection (12)} \\
\hline
priority type & 
The road user with the right of way in vehicle–VRU interactions; none for vehicle–vehicle interactions. & 
qualitative & \makecell[l]{v (134), vru (74), none (92)} \\
\hline
time on video & The time window in each 15-second video that the conflict occurs in & qualitative & Example: 3-8 \\
\hline
proximity & 
1 if the involved road users came dangerously close and their speeds left little margin to avoid a collision or injury.
& binary & \makecell[l]{0 (147), 1 (153)} \\
\hline
encroachment & 1 if the paths of the involved road users cross or would cross if no evasive action occurred & binary & \makecell[l]{0 (63), 1 (237)} \\
\hline
evasive action & 1 if a sudden action to avoid a collision occurs. If a pedestrian begins running long before a risk is present, it is not considered evasive action. & binary & \makecell[l]{0 (235), 1 (65)} \\
\hline
awareness and control & 1 if involved road users demonstrate timely awareness and action, and 0 if at least one road user was unaware of the risk, aware of the risk late, or performed a reckless maneuver with unclear awareness that required the other road user to control the situation. & binary & \makecell[l]{0 (71), 1 (229)} \\
\hline
traffic violation & 
1 if a road user runs a red light
& binary & \makecell[l]{0 (156), 1 (144)} \\
\hline
complexity & 
1 if the scene is complex: three or more road users are involved (a tight group of pedestrians counts as one), sight lines are obstructed, or if a road user involved in the conflict makes abnormal behavior (e.g., a pedestrian walking through the middle of the intersection).
& binary & \makecell[l]{0 (239), 1 (61)} \\
\hline
pavement & 1 when pavement is wet or weather is rainy & binary & \makecell[l]{0 (212), 1 (88)} \\
\hline
light & 
3 if bright daylight, 2 if cloudy daylight, 1 if mixed lighting, 0 if night.
& ordinal & \makecell[l]{0 (57), 1 (20), 2 (164), 3 (59)} \\
\hline

\hline
classification & 1 if the severity score is a 2 or 3 & binary & \makecell[l]{0 (184), 1 (116)} \\
\hline
severity score & 3 if high-risk and a close-call, 2 if significant risk, 1 if minimal risk, 0 if no risk & ordinal &

\makecell[l]{0 (92), 1 (92), 2 (93), 3 (23)} \\
\hline
description & A written description of the overall conflict. & qualitative & \makecell[{{p{\hsize}}}]{Example: A pedestrian violates a red light and begins crossing the crosswalk while a vehicle approaches at high speed without slowing down. The pedestrian is aware of the vehicle late and begins evasively running as the road users enter close proximity.} \\

\hline
\end{tabular}%
}
\label{table:data description}

\end{table*}

The panel-based evaluation of the 300 candidates assigned severity scores of 0 (no risk), 1 (minimal risk), 2 (moderate risk), and 3 (high risk) to 92, 92, 93, and 23 events, respectively.  The panel therefore rejected 184 of the 300 flagged conflicts, 61\% of what the vendor reported as near-misses. 
Events scored 3 are unambiguous near-misses, whereas score 2 contains many of the edge cases the panel discussed in its meetings, which a differently trained panel might have scored as 1. A VRU is involved in 208 of the 300 events.

%% file: sections/method.tex
\subsection{Framework overview}
\label{sec:framework}

\begin{figure}
    \centering
    \includegraphics[width=1\linewidth]{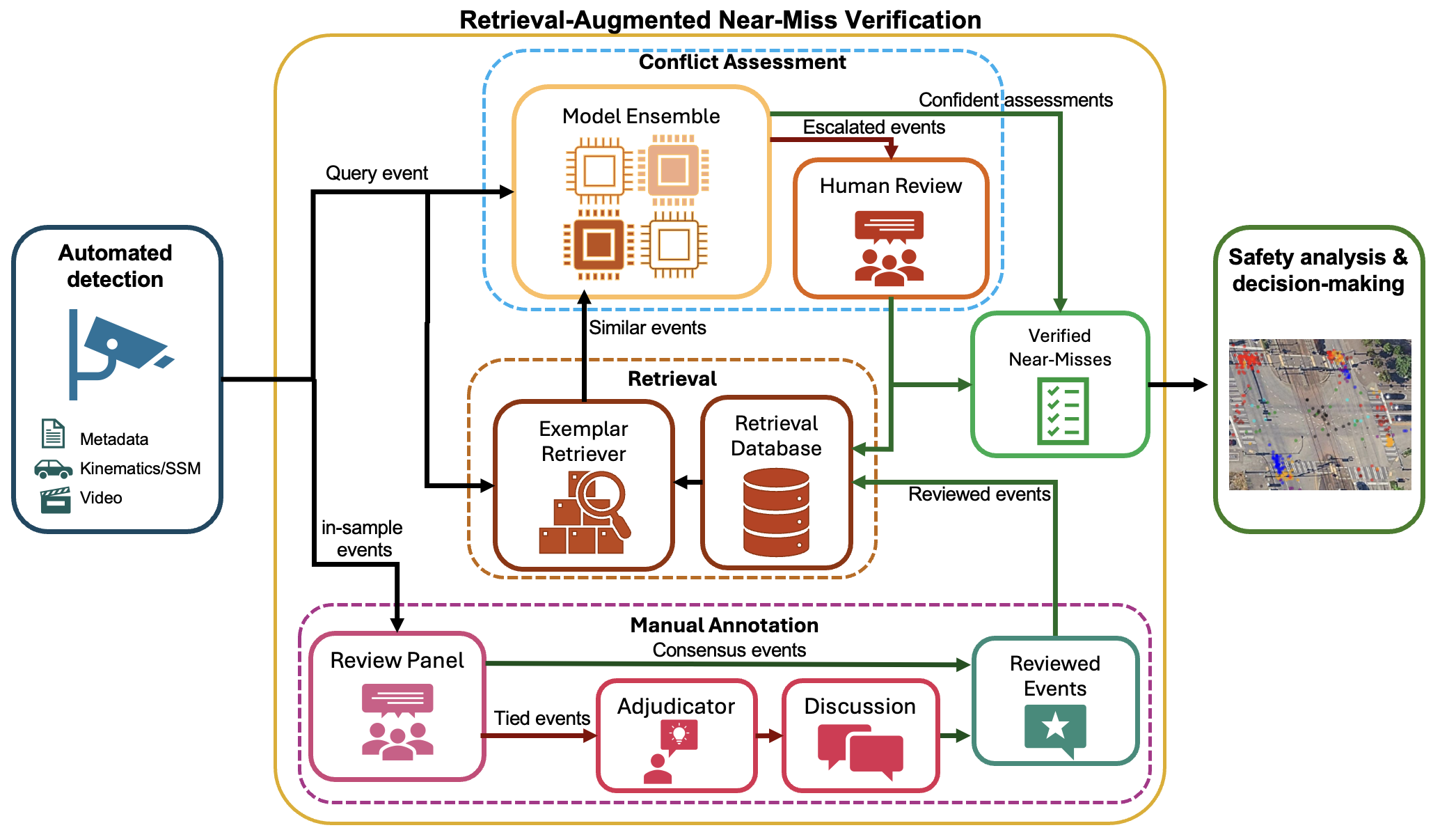}
    \caption{The designed retrieval-augmented near-miss verification framework under three stages:  pre-annotation,  retrieval, and conflict assessment.}
    \label{fig:framework}
\end{figure}

Fig.~\ref{fig:framework}  presents the proposed framework, which replicates the panel review procedure in three stages: pre-annotation, retrieval, and conflict assessment. In the pre-annotation stage, a set of events is selected and analyzed by a panel of trained reviewers to determine the severity of each candidate and create the retrieval database.
In the retrieval stage, each new detection is compared against that database and its most similar reviewed events are selected by a custom-designed exemplar retriever.
 During conflict assessment, a VLM receives the event video and SSM data as inputs, together with a prompt defining near-miss terminology and observation site traffic rules.
 Under zero-shot prompting, the model relies on these inputs alone. Under retrieval-augmented few-shot prompting, the prompt also includes similar human-reviewed events selected by the exemplar retriever and their panel-assigned labels. Both strategies produce the same structured outputs: a severity score, near-miss classification, identified safety factors, and event description. 
Several models can assess each event this way, and their judgments are then combined into a single verdict, with contested events escalated to a human reviewer. 
Human review of contested events improves the quality of the final verdicts and, in deployment, can add expert-labeled edge cases to the database, improving its representativeness over time.

A key design here is retrieval-augmented assessment. Near-miss identification is a subjective judgment with no widely accepted definition, and available traffic safety datasets rarely define it.
In roadside data, any detections are edge cases, on which experts may disagree about whether the event counts as a near-miss and should enter any analysis or decision. 
Retrieval from a reference set of events reviewed by the deploying agency or vendor settles those questions and keeps assessments aligned with their criteria.
It further addresses hallucination and robustness, which \citet{wang_vision-language_2026} identify as central challenges for VLMs in traffic safety analysis.

 Another key design is the human-VLM hybrid ensemble that carries out the conflict assessment stage. This design has two elements: an ensemble of model raters and an escalation path to a human reviewer. As discussed in Section~\ref{sec:ensemble_lit}, raters that do not fail in the same way give a broader perspective and reduce individual model bias, in the same way that a panel reduces individual bias in human annotation. This matters here because a VLM carries biases from its design and training material, especially when it is not fine-tuned with traffic safety data, or when the retrieval database is not representative enough for the query event.

The escalation mechanism addresses a different problem. 
On one hand, near-misses are safety-critical, high-stakes events that need human supervision. Ambiguous events in particular must reach a reviewer if the system is to carry operational value in real deployments.
On the other hand, severity scoring is subjective, so not every event has a single correct answer, and the framework needs to account for uncertainty.
The reference labels are a consensus rather than a measurement (see Section~\ref{sec:panel_method}), so for the events the panel itself argued over, there is no gold standard to match.
Such disagreement is expected even in well-defined annotation tasks, where differences between reviewers, the characteristics of the event, and attention slips or fatigue all play a part when the judgment is complex \citep{basile-2021-disagreement}. While metrics such as F1 matter, they are not the whole picture, since they reward deciding every event. A framework for this task should  also be judged on how well it separates the events it can decide from the ones it should flag for a reviewer. The aim is therefore to reduce human labor, not to remove it, and ensemble disagreement is what makes the flagging possible.

The following subsections describe our design of each of the three stages: pre-annotation, the exemplar retriever, and the conflict assessment module.

\subsection{Pre-annotation and panel review protocol}
\label{sec:panel_method}

The pre-annotation stage requires a set of events reviewed under consistent definitions of traffic risks and consequences, e.g., by a transportation management agency's own definitions. 
In this study, the labels were produced with a structured, consensus-based panel-review procedure informed by traffic-conflict observation manuals and related studies \citep{laureshyn_swedish_2018, parker_traffic_1989, hankey_description_2016, madsen_video_2018, sengupta_evaluating_2024},
 described in full in \citet{keshavarz_panelMethod_2026} and summarized here.
 
Five trained reviewers independently examined each candidate event, assigned a severity score from 0 to 3 (see Section~\ref{sec:dataset}), 
 and provided a brief rationale using a shared safety vocabulary developed through a literature review and consultation with traffic safety experts during training. The vocabulary covered proximity and collision risk, encroachment (overlap) of users’ trajectories, speed, road-user involvement, evasive action, proper awareness and control by both users, traffic violations, scene complexity, and environmental conditions. Events receiving a score of 2 or 3 from a majority of reviewers were classified as verified near-misses. Events with only a narrow majority (3-to-2 votes) went through an adjudication process. Such events were first reviewed by a sixth independent reviewer with higher domain expertise and were then discussed by all six panel members to reach consensus, if the sixth reviewer favored the minority of votes. 
This review protocol was deliberately designed to address reliability, validity, bias, and inter- and intra-observer variations \citep{chin_measurement_1997, brunye_human_2026}.

\subsection{Exemplar retriever}
\label{sec:retriever}

To provide relevant few-shot exemplars for each query, a multimodal semantic-physical retriever returns similar previously reviewed events with their human labels and annotations. 
The retriever embeds the query and every event in the reviewed pool, then ranks them by embedding similarity and returns the closest matches. An event is represented by three blocks, based on the standard outputs of the detection system described in Section~\ref{sec:dataset}: the video clip, the system’s text metadata, and the physical measurements including SSMs. 
Each block is embedded and scored separately, as described in Section~\ref{sec:simcal}. Human labels  are used only to define ideal retrievals and to tune the weight of each block in the final similarity score (Section~\ref{sec:gtsim}).

\subsubsection{Similarity calculation}
\label{sec:simcal}
\begin{figure}[h]
\centering
\includegraphics[width=0.9\textwidth]{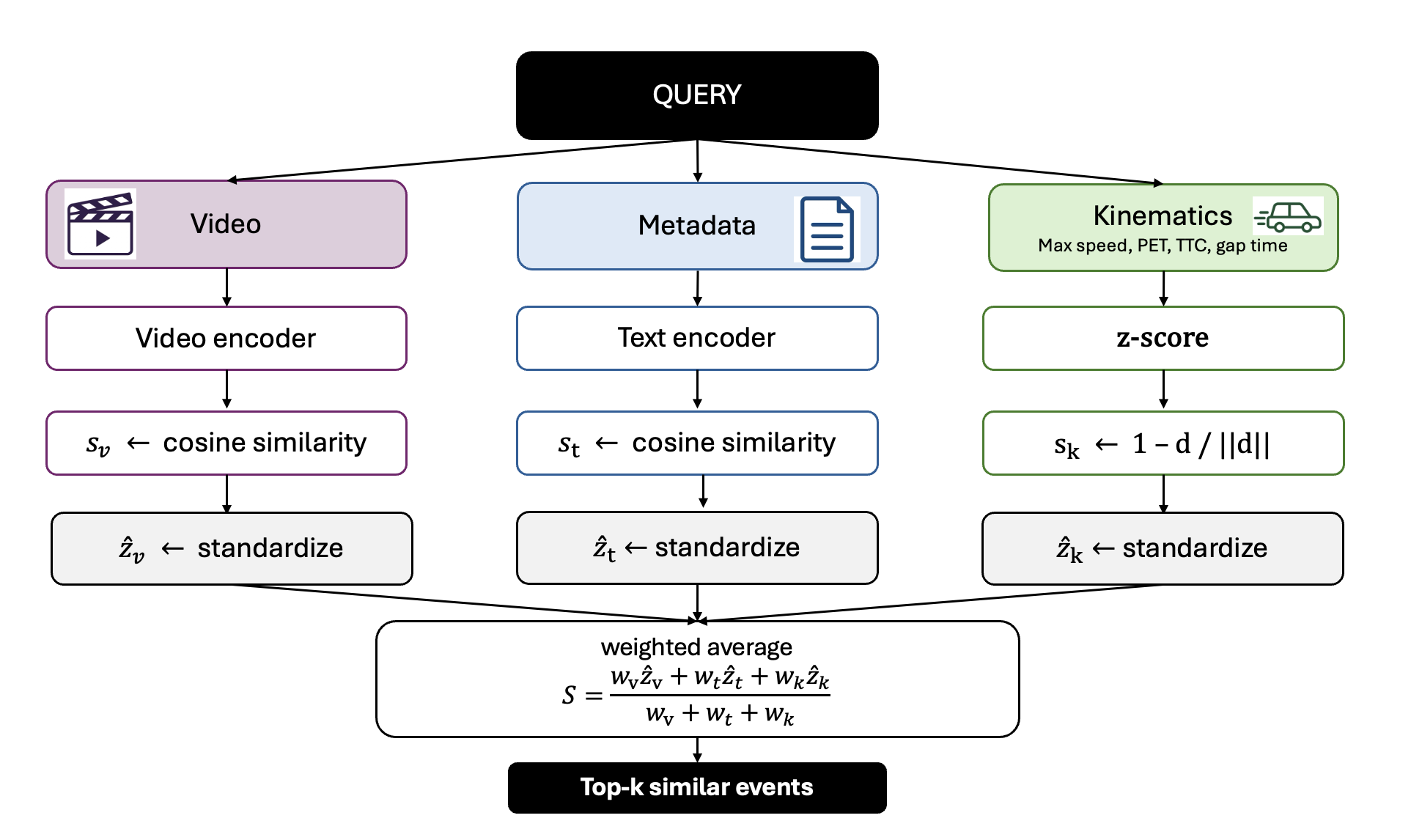}
\caption{The embedding and similarity calculation schema. Each query is divided into three representations, which are individually embedded. When calculating similarity with another event, each embedding is separately processed before being standardized and averaged to obtain a final similarity score.}\label{fig:similaritySchema}
\end{figure}

To find similar events to query $q$ among a pool of candidates $J$, a similarity score $S(q,j)$ is calculated by comparing videos, metadata texts, and kinematic measurements of the query and each pool candidate $j\in J$. 
As summarized in Fig.~\ref{fig:similaritySchema}, the similarity for each block is scored separately, and a weighted average of the standardized block scores forms the overall similarity. For the video and text blocks, the score is the cosine similarity of their L2-normalized embedding vectors, denoted $s_v$ and $s_t$.

Numerical quantities are deliberately excluded from the text block, because a text embedder may not properly preserve numerical differences and physical magnitudes. They are therefore handled differently in the kinematics block. 
This block contains maximum speed, PET, TTC, and gap time, each standardized by its own mean and standard deviation over the pool, and the distance between query and pool events is computed through $z$-scores. 
The detection system reports an SSM only when it falls below the vendor’s internal threshold, so most events carry only some of the four, and missing values should be handled explicitly. The distance between a query and a candidate therefore accumulates over the four measures, with an explicit rule for the missing ones:

\begin{equation}
\label{eq:kinematicsBlock}
d(q, j) = \sum_{s \in \text{kinematics}} \delta_s =
\begin{cases}
|z_s(q) - z_s(j)| & \text{both present} \\
\lambda \ (\text{absence penalty}) & \text{exactly one present} \\
0 & \text{both missing}
\end{cases}
\end{equation}
where $z_s(\cdot)$ is the standardized value of measure $s$ and $\lambda$ is an absence penalty. 
A measure reported for one event but not the other marks a scene dynamic the other did not produce, so the two are taken to be less alike. The rule therefore charges a fixed cost $\lambda$ to account for this.
In contrast, when a measure is missing from both, neither event crossed the vendor’s threshold for it, so the two agree on that dimension and nothing is added to the distance.

The distance is converted to a kinematic similarity $s_k$ from 0 to 1, relative to the spread of distances observed for that query:

\begin{equation}
s_k(q,j) = 1 - \frac{d(q,j)}{\|\mathbf{d}(q)\|_2}
\end{equation}
where $\mathbf{d}(q)$ is the vector of kinematic distances from $q$ to all candidates. Through this conversion, the similarity of two events with no distance becomes $1$.

Because the three blocks produce similarities on different scales, each is standardized per query across candidates, giving $\hat{z}_v$, $\hat{z}_t$, and $\hat{z}_k$.
The final similarity score is used to rank candidates for a given query, which is an average of the standardized  scores weighted by tuned hyperparameters: 

\begin{equation}
S(q,j) = \frac{w_v \hat{z}_v(q,j) + w_t \hat{z}_t(q,j) + w_k \hat{z}_k(q,j)}{w_v + w_t + w_k}.
\label{eq:finalSim}
\end{equation}

\subsubsection{Ground-truth similarity and weight tuning}
\label{sec:gtsim}
Both evaluating retrieval and tuning the modality weights in Eq.~\eqref{eq:finalSim} require a reference for which exemplars should have been returned for a given query. 
That reference is a notion of ideal similarity between two events, which is supplied by the human review labels from Table~\ref{table:data description} based on the data collection discussed in Section~\ref{sec:panel_method}. 
We first define a graded label error $E(q,j)$ for a query $q$ and a pool candidate $j$ to measure how far apart their labels are.
Ideal retrieval is then defined as returning the top $k$  events with the smallest $E$ relative to the query. The retrieval quality can be graded against the label error $E$ and ideal retrieval using two complementary measures: mean top-$k$ error and normalized discounted cumulative gain (nDCG). By evaluating the retrieval quality on different modality weight combinations in Eq.~\eqref{eq:finalSim}, we tune those weights by grid search.

In this work, the graded label error $E(q,j)$ is defined as:
\begin{equation}
E(q,j) = C(q,j) + \delta_{control} + \delta_{complexity} + \delta_{environment} + \delta_{path},
\label{eq:label_error}
\end{equation}
where all five terms are computed from the panel labels in Table~\ref{table:data description}. The first, $C(q,j)$, compares the interaction configuration and ranges from 0 to 3, based on the movement and priority type labels. The remaining four $\delta$ terms each range from 0 to 1 and cover the panel-assessed scene conditions: (i) awareness and control together with evasive action, (ii) scene complexity, (iii) lighting and pavement, and (iv) path encroachment. When a term combines two labels, it takes the fraction of the two on which the events differ, that is 0, 0.5, or 1.

By design, our definition covers different aspects of a near-miss event, with the greatest emphasis on $C(q,j)$ that includes which users were involved, how they were moving, and which held priority. 
The intuition is that an event between two vehicles should not be retrieved for a vehicle to VRU query because they are different interaction types, even when the two agree on scene conditions such as evasive action at night.
Within the same interaction type, $C$ adds one point when the vehicle movements do not match; for vehicle to VRU conflicts, a further point is added when the two events differ in which user holds the right of way. When the two events belong to different interaction types, $C$ takes its maximum of 3 and the finer comparisons are skipped, since such events are treated as incomparable.

Under this definition, $E$ reaches $7$ at its maximum, and a difference in the interaction (i.e., $C$) itself outweighs any single scene condition, while the four $\delta$ terms together can dominate when several disagree at once. 
The terms defined here follow the attributes recorded in this dataset, and both the measures themselves and their relative weights can be redefined to suit the labels available at another site and the notion of comparability an agency wishes to apply. 

To evaluate the retrieval quality, we report average mean top-$k$ error and average nDCG  over the evaluated queries. Mean top-$k$ error evaluates the retrieved set without considering the order of retrieved events. For each query $q$, the candidates are ranked by similarity score $S$, and the label error of the top $k$ is averaged as:

\begin{equation}
e@k(q) = \frac{1}{k} \sum_{j \in \text{top-}k(q)} E(q,j),
\end{equation}
where $j$ indexes the retrieved candidates. $e@k(q)$ shows the average dissimilarity between a query and the exemplars retrieved for it where a lower value is better. Because this value has no natural scale, it is interpreted against the ideal top-$k$ error, 
obtained from the $k$ candidates with the smallest label error $E$. This is the lowest value any retriever could reach on a given pool.
The gap between the two shows how far the retrieval outputs fall below the ideal exemplars the pool could have supplied.

nDCG evaluates the ordering of the retrieved list based on relevance to the query $q$, rewarding low-error exemplars that appear near the top. This metric requires a non-negative \emph{relevance} value for each candidate $j$, defined by Eq.~\eqref{eq:relevance}:

\begin{equation}\label{eq:relevance}
rel(q,j) = 1 - \frac{E(q,j)}{E_{max}},
\end{equation}
where $E_{max}$ is a fixed normalizing constant no smaller than the largest label error observed in the dataset, so that relevance remains non-negative. 

Discounted cumulative gain $DCG$ sums the relevance of the top $k$ retrieved candidates, weighting each by its position in the returned set.
Ideal DCG ($IDCG$) is the same sum computed over the top $k$ ideal candidates in the pool, placed in descending order of relevance.
These two are obtained by Eq.~\eqref{eq:dcg}:
\begin{equation}
\label{eq:dcg}
DCG@k(q) = \sum_{i=1}^{k} \frac{rel(q,j_i)}{\log_2(i+1)}, \qquad 
IDCG@k(q) = \sum_{i=1}^{k} \frac{rel(q,j^*_i)}{\log_2(i+1)}, 
\end{equation}
where $i$ is the rank, $j_i$ is the candidate returned at rank $i$, and $j^{*}_i$ is the candidate at rank $i$ of the ideal ordering.
Finally, $nDCG$ normalizes the weighted relevance sum of the retrieved candidates by the largest value obtainable for that query:
\begin{equation}
nDCG@k(q) = \frac{DCG@k(q)}{IDCG@k(q)}.
\end{equation}
This normalization maps $DCG$ to $[0,1]$ so that the metric remains comparable across different queries.

The two measures are reported together because they answer different questions: mean top-$k$ error asks whether the retrieved exemplars are collectively appropriate, and nDCG asks whether they are also correctly ordered.
The modality weights $(w_v, w_t, w_k)$ and the absence penalty $\lambda$ are selected by grid search against the metrics introduced here (see Sections~\ref{section:retrievalexperiment} and \ref{sec:retrieval} for more details). 

\subsection{Conflict assessment}
\subsubsection{Single-VLM method}
\label{sec:single-vlm}

\begin{figure}
\centering
\includegraphics[width=0.9\textwidth]{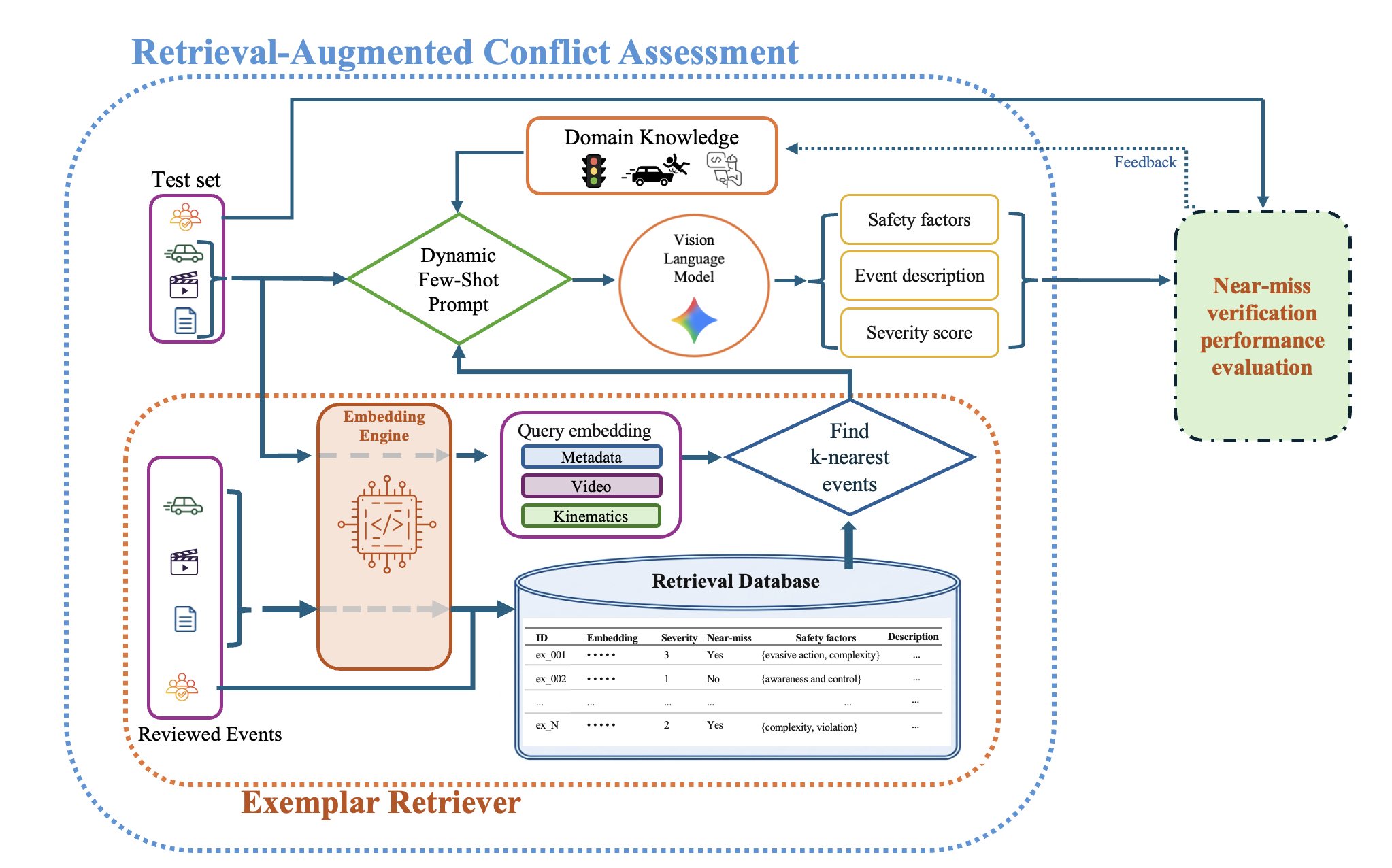}
\caption{Single-VLM retrieval-augmented conflict assessment design}
\label{fig:single-vlm}
\end{figure}

When a single VLM is used for conflict assessment, the model receives a flagged event and returns the same output the panel produces: a rating for each safety factor, a short description of the event, and a severity score with the near-miss classification (Fig.~\ref{fig:single-vlm}). The model is given the video clip of the detection together with the surrogate measures reported by the system. Under zero-shot prompting, it works from these inputs alone. Under retrieval-augmented few-shot prompting, the retrieved exemplars are added to the same instruction, each with its own clip, its kinematics, and its panel-assigned factors and severity score.

The VLM instruction supplies the panel's definitions, severity scale, and safety factors from Section~\ref{sec:panel_method}.
 VLMs can hallucinate violations when signal phase, road geometry, and trajectories are unavailable \citep{wang_vision-language_2026}. 
The instruction therefore states explicitly the traffic rules the review panel applied, such as right-of-way rules and protected turns at the observation site.
After domain knowledge grounding, 
the instruction requests the output in a fixed structure using chain-of-thought (CoT) prompting.
The model is asked to first identify the user classes and their movements, then rate the safety factors, and only then produce the description, the severity score, and the classification, so that the score follows from the factors the model rated. 
The prompts are provided in \ref{sec:appA}, and the same instruction is used by every model and at every number of exemplars in our experiments.

\subsubsection{Ensemble method}
\label{sec:ensemble}

\begin{figure}
    \centering
    \includegraphics[width=0.9\linewidth]{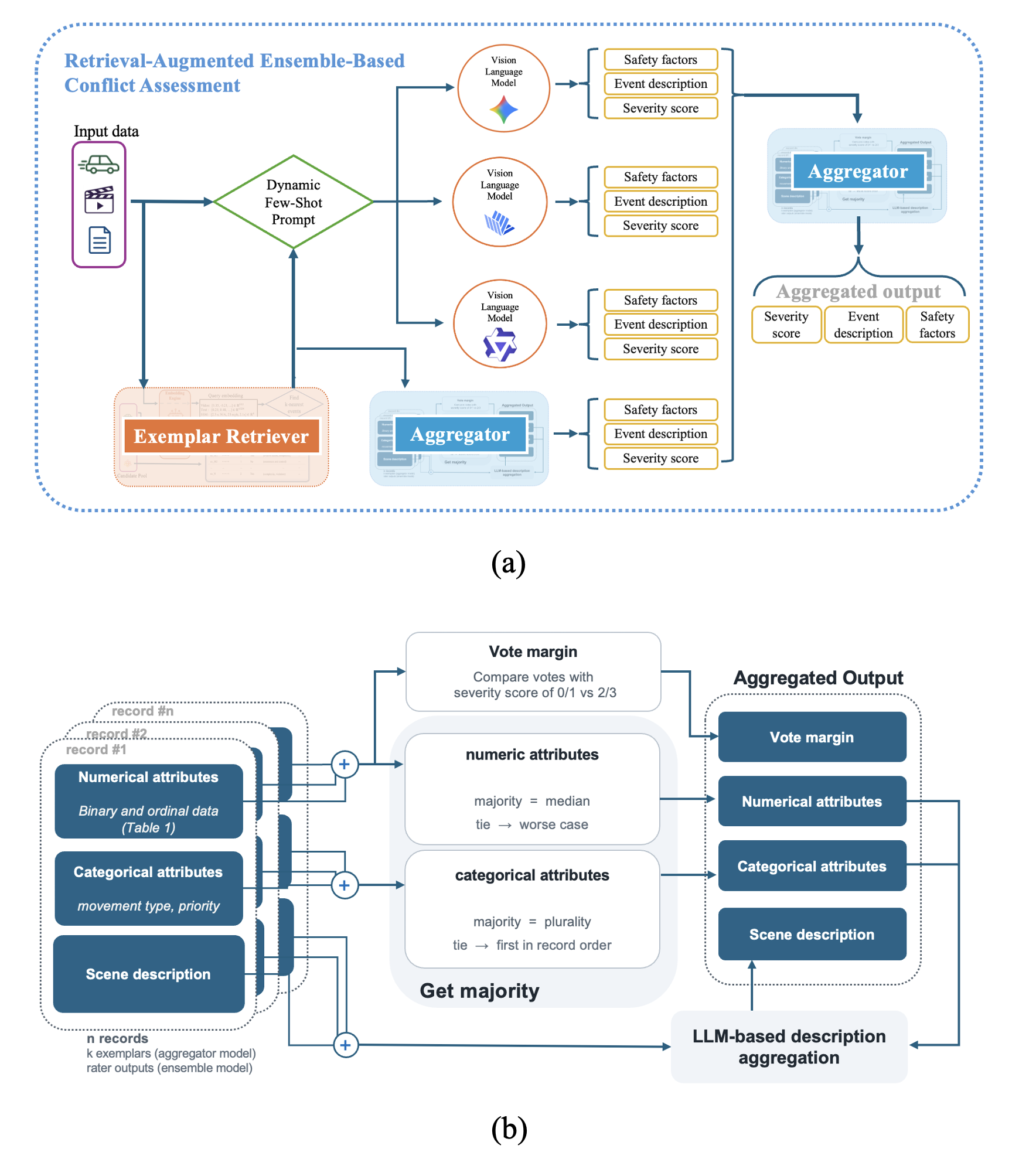}
    \caption{(a) Ensemble design and (b) aggregation rule. Numerical and categorical attributes from Table~\ref{table:data description} are combined by majority voting, and a language model then writes one cohesive description from the raters' descriptions and the aggregated factors and severity score. The aggregator serves both as a standalone baseline and as one of the ensemble's raters, and the same rule combines the raters' outputs.}
    \label{fig:ensemble}
\end{figure}

 A single-VLM as described in Section~\ref{sec:single-vlm} with a specific foundational VML is called a \textit{rater} for near-miss verification. Applying different foundational VLMs lead to different raters. The ensemble combines the assessment results of all raters to produce a consensus or elevates to human review. Each rater receives the same event, the same instruction, and the same retrieved exemplars, and returns the same structured output, so the raters differ only in the foundational model that produces the judgement (Fig.~\ref{fig:ensemble}a). The ensemble also includes one non-generative rater, the aggregator, which decides from the panel labels of the retrieved exemplars alone and never examines the event itself. It therefore cannot inherit reasoning errors that the VLMs may share through their overlapping training material. 
This model also serves as a standalone baseline in the experiments.
The same rule combines the raters' outputs into a single verdict. All raters judge independently, with no interaction or debate between them.

Fig.~\ref{fig:ensemble}b shows how the rater outputs are combined into a single verdict by majority voting. 
Categorical attributes, such as the movement type, are combined by plurality, meaning the value reported by the largest number of records is selected even if it does not reach a majority.
Numerical attributes (the severity score and the safety factors) are combined by taking the median across records, which is the majority rule applied to an ordered scale. Where an even number of records leaves two middle values in disagreement, the tie resolves toward the worse case as a simple adjudication rule. 
 The near-miss classification is then derived from the aggregated severity score at the threshold of 2.
 For each event, the vote margin is the difference between the number of records scoring it 2 or 3 (which are near-misses) and the number scoring it 0 or 1. Events with an exact tie are escalated for human review. The rule still returns a verdict for them, resolved toward the worse case, but the event is flagged rather than treated as settled.
 Finally, the free-text descriptions are merged by a language model that receives every record's description together with the already-aggregated attributes, so the synthesized description stays consistent. The text aggregation prompt is presented in Prompt~\ref{prompt:aggregator} in \ref{sec:appA}.

%% file: sections/experiments.tex
\subsection{Data preparation}
\label{sec:dataSplit_EDA}

To conduct the near-miss verification experiments, the 300-event dataset is split into a candidate pool of 200 events and 100 held-out queries using seed 42. 
All 200 pool events are embedded and retained as the retrieval database,
and all conflict-assessment results reported here are for the 100 held-out
events. 
The held-out events contain 29, 30, 33, and 8 candidate near-misses with severity scores of 0,1,2, and 3, respectively, resulting in a test set of 41 verified near-misses and 59 false positives detected by the SSM-based system. 

To use the exemplar retriever for near-miss verification, parameter tuning is required first. These tuning runs use only the 200-event retrieval database; the 100 events
reserved for downstream conflict assessment are not used to select the
retrieval hyperparameters. In each run of the grid search, 50 events are held out as queries, and the remainder forms the candidate pool, with pool size varied across 50, 100, and 150 events. Each configuration is repeated over ten random seeds from 0 to 9 to determine the in-pool/held-out split.

 For few-shot exemplars, the panel’s annotations supply a shorter conflict window than the vendor’s 15-second clip, 5 s on average, which is used in the multimodal few-shot prompts in place of the full clip. This reduces token usage while still passing the VLM the critical portion of the vendor-supplied video. For each query event, the prompt instead uses a fixed 2 to 10 s window: 
it covers the start and end of the conflict, contains the panel’s annotated window in full for 294 of the 300 events, and costs roughly half the tokens of the full 15-second clips.

\subsection{Exemplar retrieval tuning}
\label{section:retrievalexperiment}

The modality weights were selected by grid search over the simplex $w_v+w_t+w_k = 1$ against $nDCG@10$.
Different absence penalties $\lambda$ from 1.0 to 3.0 were tested, and retrieval depth was swept over $k = 1, 3, 5, 7$ and $10$.
Each event is embedded in three blocks. The video block uses InternVideo2-Stage2-1B-224p-f4 video encoder that samples four frames from a given video and encodes them into a 512-dimensional L2-normalised vector \citep{wang_internvideo2_2024}. The text block serialises the detection system's structured metadata as a key–value string and embeds it with bge-large-en-v1.5 \citep{xiao_c-pack_2024} into a 1024-dimensional L2-normalised vector. The kinematics block holds maximum speed, PET, TTC, and gap time, each standardized over the pool, giving four dimensions with missing values retained and handled by Eq.~\eqref{eq:kinematicsBlock}.

\subsection{VLM-based conflict assessment }
\label{sec:vlm_experiments}
\subsubsection{Model specification and prompting}\label{sec:modelspecification}
We used one proprietary and two open-weight general-purpose VLMs with good performance on kinematic inference in the QuantiPhy benchmark \citep{puyin_quantiphy_2025}: Gemini-3.5 Flash \citep{google2026gemini35flash}, Qwen3VL-8B-Instruct \citep{Qwen3-VL}, and InternVL3.5-8B \cite{wang2025internvl3_5}. All conflict assessments by these models are performed at temperature 0, with videos fed at a 2 fps sampling rate. 
The Gemini-3.5 Flash model uses high reasoning effort and high media resolution for conflict assessment. 
 We also use this model for description aggregation at temperature 0.1 and as the judge for the description metric defined in Section~\ref{sec:metrics}.

Experiments were run under zero-shot and few-shot assessment at $k = 1$, $3$, $5$ and $7$. 
Few-shot exemplars are obtained through our proposed exemplar retrieval module.
All three VLMs use the same prompt structure, which is designed to provide a VLM with enough safety domain grounding and understanding of the data.
The system instruction is assembled from three blocks, a base block, a structured CoT block, and an input-format block, shown separately in \ref{sec:appA}. These were adjusted by running experiments on retrieval database events, before any run on the test dataset.

\subsubsection{Assessment designs and baselines}

To investigate the performance of VLMs in near-miss verification, single-VLM and ensemble models are compared against baseline designs. In particular, we run five model designs to answer ablation questions: 

\begin{itemize}
    \item \emph{Single-VLM model} (section: \ref{sec:single-vlm}) which refers to a VLM (based on one of the three foundational models described in Section \ref{sec:modelspecification}) that is fed by similar exemplars drawn through the proposed retrieval mechanism. 

    \item \emph{Random model} which describes single-VLM models that are fed by randomly drawn exemplars from the same 200-event retrieval database. This ablation allows us to study the effect of using similar versus random few-shot exemplars.
    
    \item  \emph{Logit model}: An ordered logit model trained on the 200 pool events using the panel's own factor ratings, then applied to the safety factors a VLM extracted for each held-out event. Its inputs are the eight binary and ordinal safety factors, movement type, right-of-way, and the vendor's recorded maximum speed, and the output is the predicted severity score from 0 to 3. By comparing a single-VLM model with a traditional statistical model's inference on its extracted factors, we can evaluate the VLM's scoring step which is  after its factor-extraction step, based on the system instruction prompt.   
    
    \item \emph{Aggregator-only model}: This model directly feeds retrieved exemplars into the aggregator module described in Fig.~\ref{fig:ensemble}b without any VLM models in the loop. This model shows us how representative the retrieved exemplars are and allows us to understand how effective a VLM model can be in reasoning compared to a simple aggregation tool that is fed with the same training examples and does not see the input data.

    \item \emph{Ensemble model} (section~\ref{sec:ensemble}), which combines four raters (three single-VLM models and the aggregator model) and is designed to improve performance, robustness, and enable expert-level escalation for edge cases.
    Events on which the ensemble raters split evenly are reported separately, and an oracle variant in which those tied events receive perfect labels bounds what a hybrid system with expert review of contested cases could achieve.
    
\end{itemize}

\subsubsection{Evaluation metrics}
\label{sec:metrics}

Model outputs are evaluated against the panel consensus labels along severity score, near-miss classification, and event description. Because severity is measured on an ordinal scale from 0 to 3, agreement is evaluated using quadratically weighted kappa (QWK). Weighted kappa corrects for agreement expected by chance while assigning larger penalties to disagreements that are farther apart on the severity scale; thus, confusing scores 0 and 3 is penalized more heavily than confusing scores 2 and 3 \citep{cohen_weighted_1968}. Mean absolute error (MAE) is also reported to express the average difference between the predicted and panel-assigned scores in severity points. QWK and MAE are complementary: QWK measures chance-corrected agreement, whereas MAE measures the magnitude of disagreement.

Near-miss classification is evaluated using Cohen’s $\kappa$, recall, precision, and F1, with near-miss treated as the positive class. Cohen’s $\kappa$ measures agreement between the model and panel labels after accounting for agreement expected by chance \citep{cohen_coefficient_1960}.
Recall carries more operational weight than precision and F1 measures in this setting since a missed near-miss is removed from safety analysis entirely and cannot be recovered downstream, whereas a false positive costs only the review time needed to reject it.

Generated descriptions are evaluated using the Information Matching Score (IMS) proposed by \citet{zhang_when_2025}. Conventional text-generation metrics such as BLEU and ROUGE primarily measure word or phrase overlap and may assign similar scores to descriptions that differ in safety-critical meaning. For example, an incorrect road-user type, movement, or yielding action may fundamentally change the interpretation of an event even when most of the wording matches the reference. 
IMS instead uses an LLM-as-judge to assess whether the generated description preserves the safety-critical content of a reference description and assigns an alignment score. The scoring prompt and scale are provided in Prompt~\ref{prompt:ims}. 
Each event’s IMS is the mean of three independent judge runs at temperature 0.5, and reported values are per-event IMS for each experiment.\newline

\begin{prompt}[h]
\begin{footnotesize}
\noindent\fcolorbox{black}{cyan!30}{%
    \begin{minipage}{\textwidth}
        {\ttfamily\textbf{ROLE:} You compare a predicted description of a traffic conflict against the ground-truth description written by a trained review panel, and score how well the prediction conveys the same safety-relevant information. \\

        \textbf{WHAT\_TO\_COMPARE:}
        \begin{enumerate}[topsep=0pt, partopsep=0pt,noitemsep, leftmargin=*]
            \item The scene. Are the road users and their movements the same? A prediction that names a different maneuver (a through movement where the panel recorded a turn), a different user, or the interaction running the other way round is describing a different event — and no amount of correct safety reasoning after that can rescue it.
            \item The safety reasoning. Does the prediction raise the same safety-relevant points the panel raised? Typically: who violated the signal, who yielded to whom, whether the users were aware and in control, whether an evasive action occurred, and how close they came.
        \end{enumerate}
        Content the panel mentions and the prediction omits counts as wrong. Judge meaning, not wording: different phrasing that preserves the same safety-relevant content is not a penalty.

        Surrogate safety measure values — times in seconds, speeds in mph — are given to the predictor as input and are not part of the panel's description. Do not credit or penalize their presence. \newline

        \textbf{SCORING:} Give a single score from 0 to 100.
        \begin{enumerate}[label=, noitemsep,topsep=0pt, partopsep=0pt,after={\vspace{\baselineskip}}]
            \item 100\ \ \ \ \ perfect alignment, nothing missing or incorrect
            \item 80-99\ \ very good alignment, only minor discrepancies
            \item 60-79\ \ good alignment, but some significant details missing or incorrect
            \item 40-59\ \ moderate alignment, noticeable errors or omissions
            \item 20-39\ \ poor alignment, many incorrect or missing details
            \item 0-19\ \ \ \ completely incorrect or irrelevant
        \end{enumerate}

        \textbf{OUTPUT:} Respond with the integer only. No prose, no units, no explanation.}
    \end{minipage}%
}
\caption{Information Matching Score (IMS) evaluation prompt.} \label{prompt:ims}
\end{footnotesize}
\end{prompt}

%% file: sections/results_retrieval.tex
\subsection{Exemplar retriever tuning}
\label{sec:retrieval}

\begin{figure}[h]
    \centering
    \includegraphics[width=0.9\linewidth]{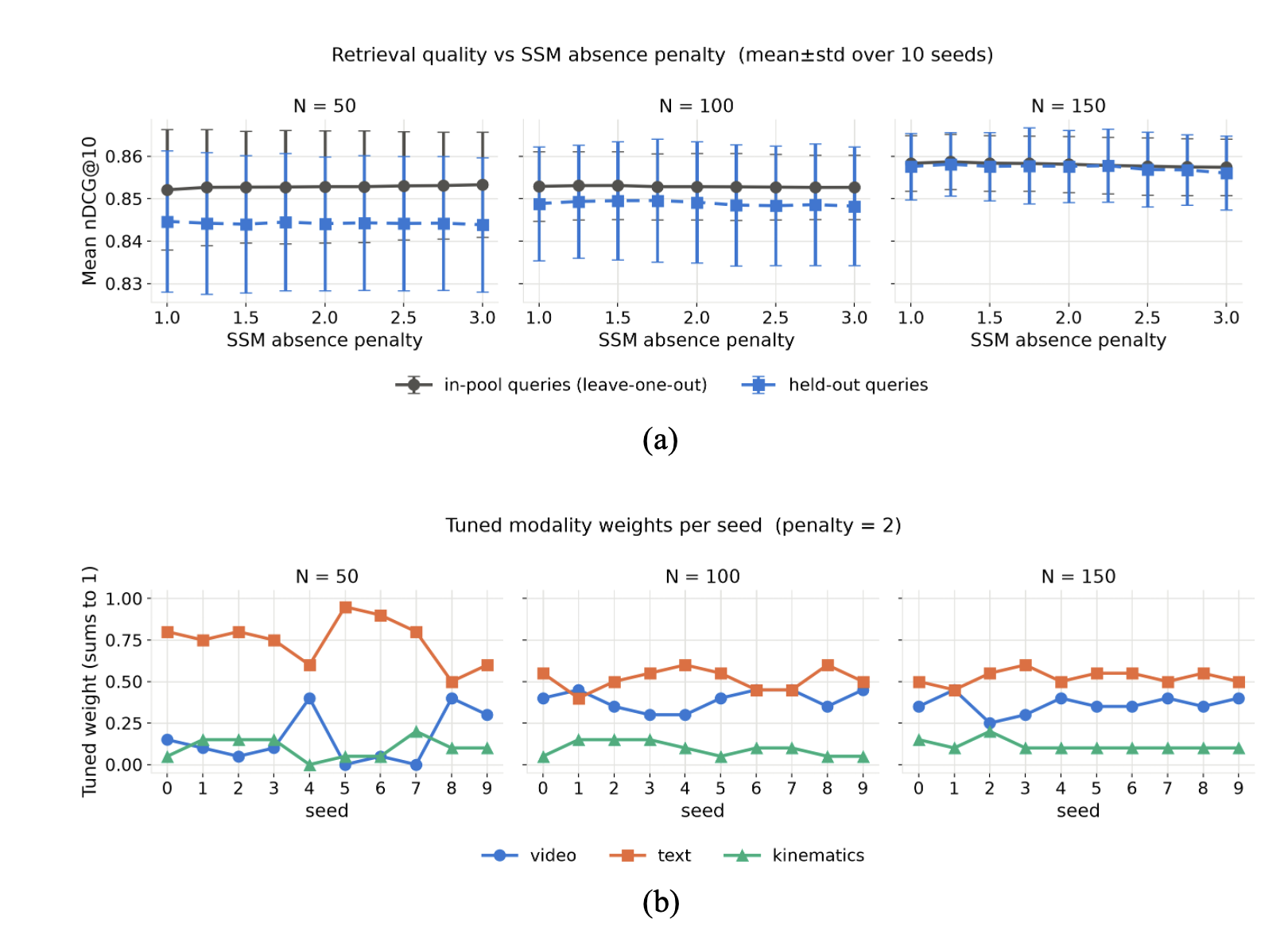}
    \caption{Retriever calibration: (a) best retrieval quality against the absence penalty $\lambda$ over 10 seeds, and (b) tuned
modality weights per seed, for candidate pools of 50, 100, and 150 events (ten seeds).}
    \label{fig:retrievalCalibration}
\end{figure}

Fig.~\ref{fig:retrievalCalibration}(a) shows retrieval quality against the absence penalty $\lambda$. For every pool size, seed, and value of $\lambda$, the modality weights were re-selected by grid search on the in-pool queries, so each point is the mean over ten seeds of the best nDCG@10 attainable at that $\lambda$. Error bars throughout denote one standard deviation across seeds.
The SSM absence penalty has no measurable effect. The curves are flat at every pool size, showing that how heavily a one-sided missing SSM is charged does not change retrieval quality. We used \textbf{$\lambda = 2$} for all remaining runs. The in-pool and held-out curves remain close throughout, indicating no overfitting, and the reduction in their distance shows higher representativeness of a larger retrieval pool. 
Furthermore, the spread of mean retrieval quality across seeds narrows, implying larger pools give more stable estimates. 

Moreover, Fig.~\ref{fig:retrievalCalibration}(b) shows the tuned weights for each seed based on in-pool queries, where the effect of pool size is clearer. With 50 events in the pool, the weights swing widely between seeds, showing reliability issues in weight estimation for small pools, and event metadata takes a dominant share. With 150, optimal weights are nearly stable across all ten seeds, and metadata and video settle at comparable shares. The kinematic weight stays small throughout all pool sizes. 

\begin{figure}[h]
    \centering
    \includegraphics[width=0.9\linewidth]{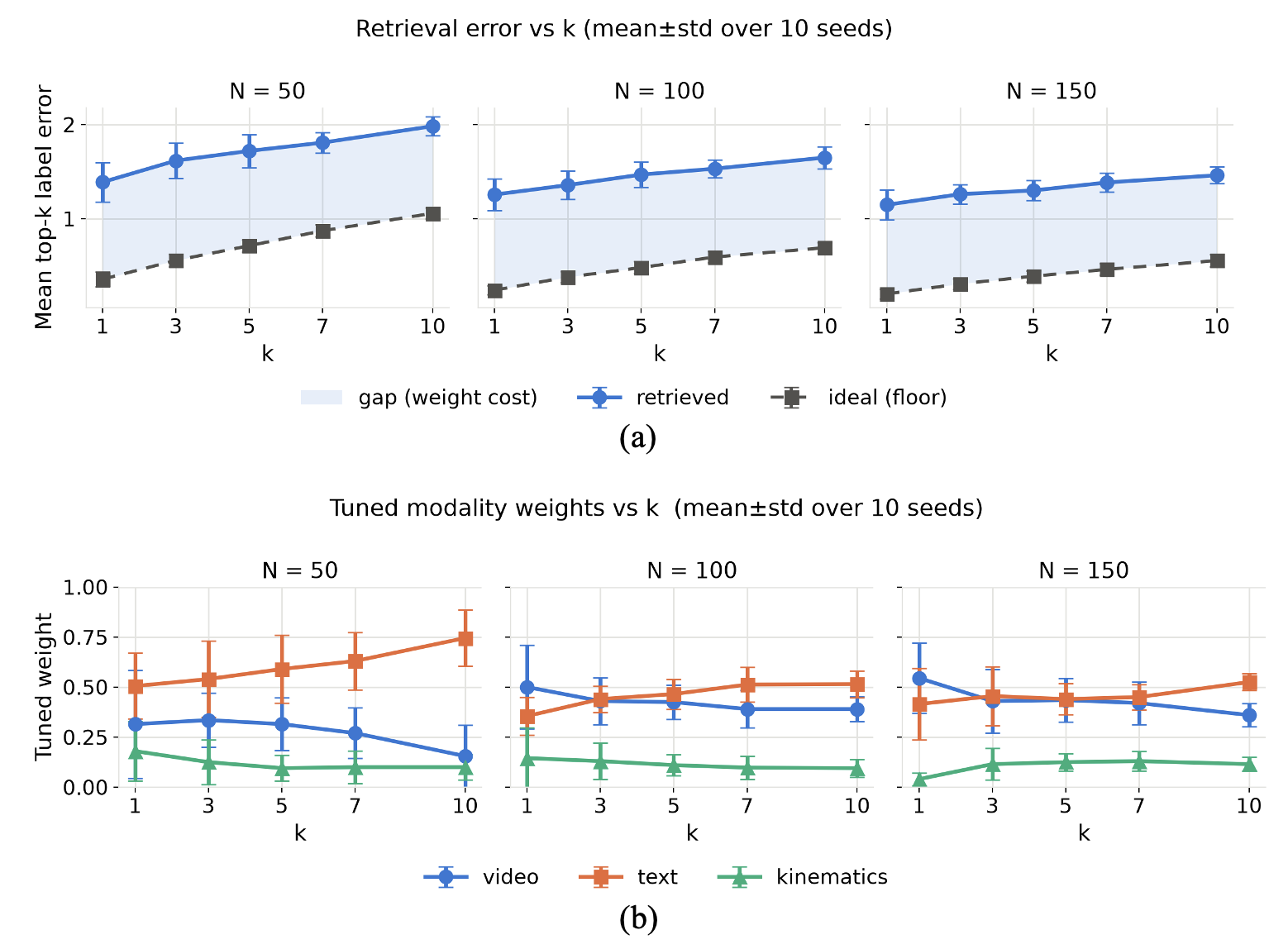}
    \caption{Effect of retrieval depth: (a) retrieved and ideal mean top-k error, and (b) tuned modality weights, for candidate pools of 50, 100, and 150 events.}
    \label{fig:retrievalDepth}
\end{figure}

Fig.~\ref{fig:retrievalDepth} varies retrieval depth. Error rises with $k$ in Fig.~\ref{fig:retrievalDepth}(a), as requesting more exemplars forces the retriever further down the ranking, and the ideal floor rises alongside it for the same reason. A larger pool lowers both curves, and the separation between them stays broadly similar across pool sizes, indicating similar retrieval quality but better retrieved exemplars with larger pools. 
Overall, Figs.~\ref{fig:retrievalCalibration} and~\ref{fig:retrievalDepth} show that a large pool makes the retriever stable, with the best weights relatively robust to the absence penalty, to the seed, and to the retrieval depth. 
For a 150-event pool the tuned configuration puts most of the weight on text, with video next and kinematics the smallest. 

\begin{figure}[h]
    \centering
    \includegraphics[width=0.8\linewidth]{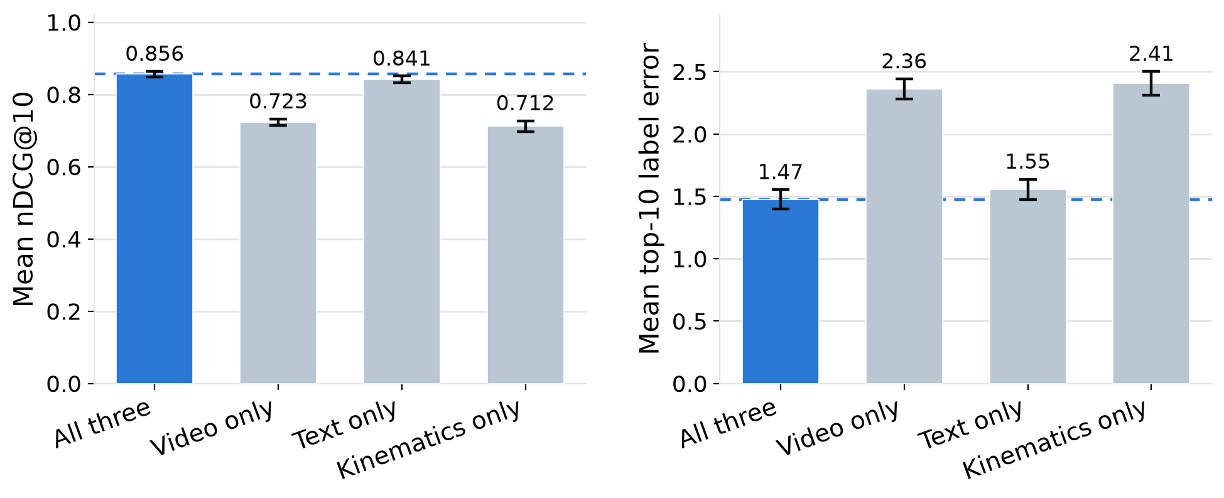}
    \caption{Contribution of each representation block at the deployed configuration, on held-out queries with a candidate pool of 150 events and $k = 10$.}
    \label{fig:representationContributions}
\end{figure}

Fig.~\ref{fig:representationContributions} isolates each block by setting the other two weights to zero. Event metadata alone recovers almost all of the retrieval quality of the full configuration, while video and kinematics are each substantially weaker alone. This is expected from how the label error is defined in Eq.~\eqref{eq:label_error} as its largest single term comes from involved users and their movements which are the attributes the event metadata carries. The full configuration nonetheless outperforms metadata alone and video and kinematics blocks carry complementary information. 
 This balance is specific to the label error in Eq.~\eqref{eq:label_error} and to the fields this vendor reports (Fig.~\ref{fig:dataOverview}), and it holds on average rather than for every event. We later show a case in Fig.~\ref{fig:sampleOutput} where the video block recovers a helpful scene feature (train) absent from the metadata and error definitions, so the ablation does not justify a text-only retriever.

\begin{figure}
    \centering
    \includegraphics[width=1\linewidth]{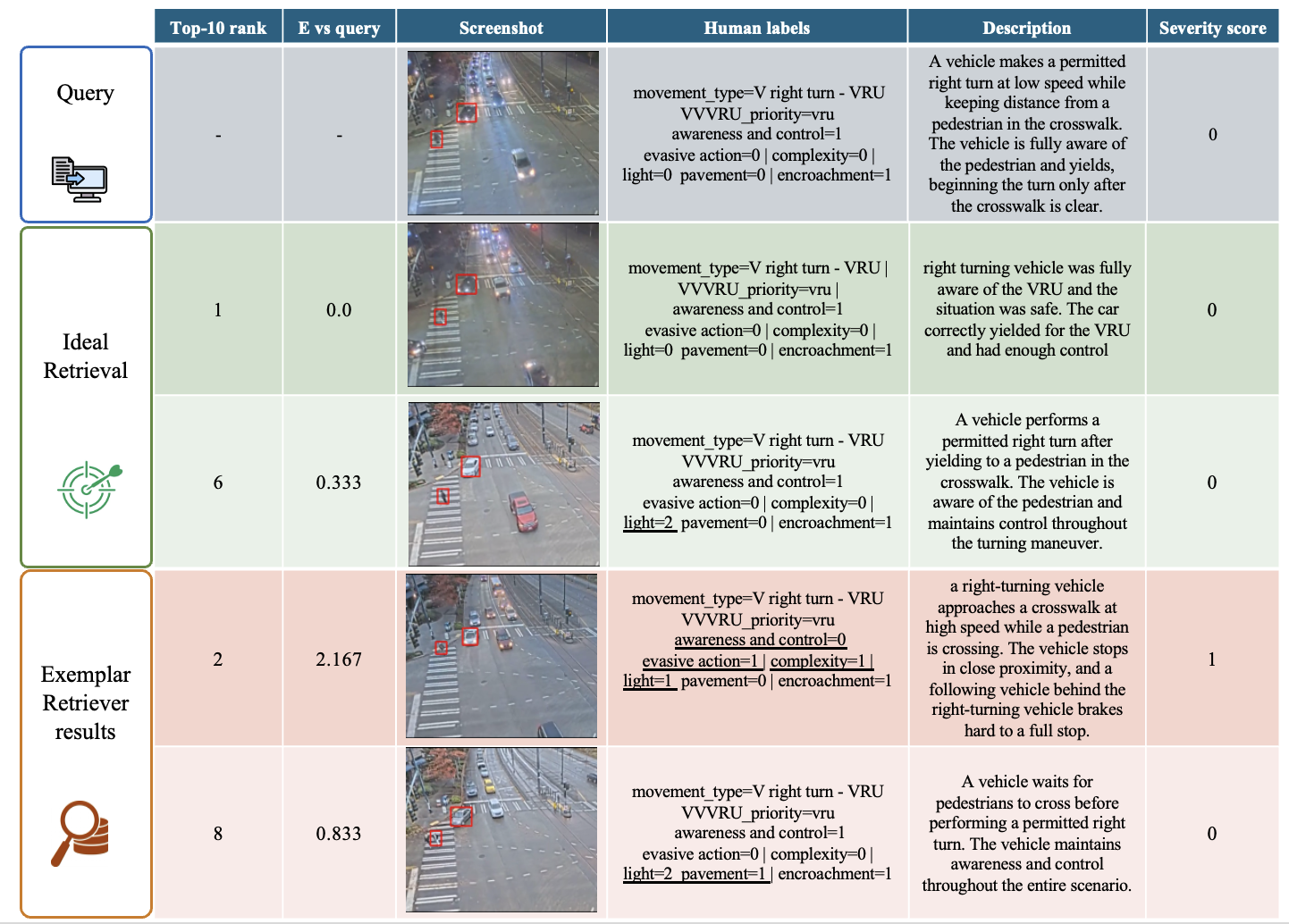}
    \caption{Retrieval for a representative held-out query at $k = 10$. Two of the ten ideal exemplars, ranked by the ground-truth label error $E$ in Eq.~\eqref{eq:label_error}, are shown against two of the ten events returned by the tuned retriever, ranked by the similarity score $S$ in Eq.~\eqref{eq:finalSim}. Underlined labels differ from the query.}
    \label{fig:sampleRetrieval}
\end{figure}

Lastly, the retriever was evaluated on the 200/100 split used for conflict assessment (Section~\ref{sec:dataSplit_EDA}), configured with the hyperparameters above and $k = 10$. Averaged over the 100 held-out events, the retrieved exemplars have a mean top-10 label error of 1.39, against 0.48 for the best available set and 3.32 for a random draw. \textbf{Retrieval therefore closes roughly two-thirds of the attainable gap.}
Fig.~\ref{fig:sampleRetrieval} illustrates the behavior for one query, showing two of the ten ideal exemplars alongside two of the ten returned by the retriever. 
Retrieved candidates are ranked by the similarity score $S$ and not by the label error $E$, so a return at rank 2 can carry a higher $E$ than one at rank 8. 
The two returns shown were selected for their relatively high label error, to illustrate a less favorable case.
Even in this case, the retriever matches the interaction itself, meaning the users involved, their movements, and which of them held priority, the attributes the label error weights most heavily. Every returned event matches the query on all three. Scene conditions match less consistently. The second-ranked return differs from the query on awareness and control, evasive action, and complexity (a third user is present), and carries a severity of 1 against the query’s 0, while the eighth-ranked return differs only on lighting and pavement and shares the query’s severity. Retrieved sets therefore contain events similar in interaction type,
but may vary in the panel’s judgments on severity and some scene conditions. Scene conditions and most safety factors are visual and rely on the video block.
Figs.~\ref{fig:representationContributions} and~\ref{fig:sampleRetrieval} suggest that the video block may not effectively resolve cues such as an abrupt braking maneuver. Three explanations are possible: these conditions carry little weight in the label error (Eq.~\eqref{eq:label_error}), so the tuning objective has little reason to favor the video block; the vendor clips are low resolution; and the video encoder samples only four frames per event, making fine details and sudden movements hard to capture.

%% file: sections/results_inference.tex
\subsection{Conflict assessment results}
\label{sec:results_assessment}

\begin{figure}[h]
    \centering
    \includegraphics[width=1\linewidth]{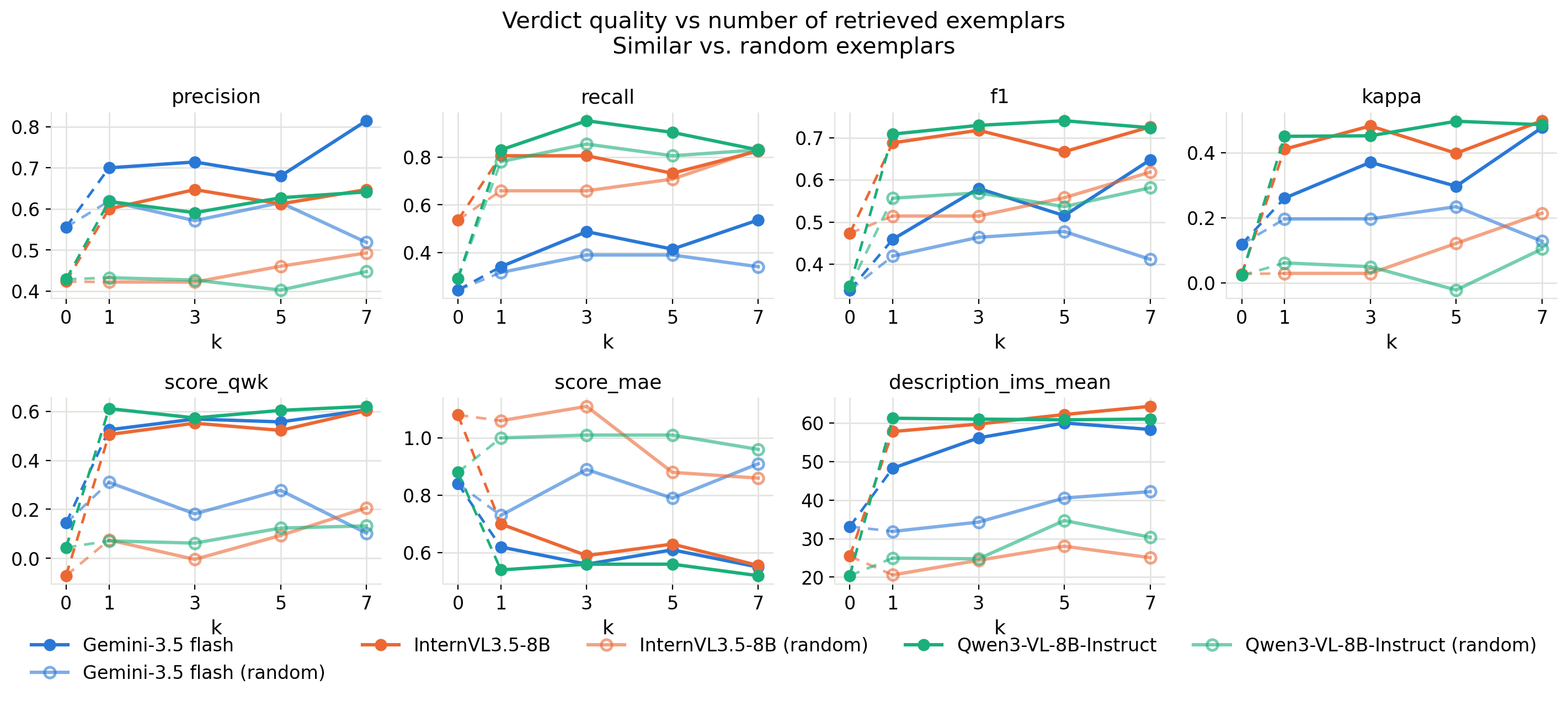}
    \caption{Near-miss verification performance of single-VLM models against Random models over number of exemplars for 100 held-out events.}
    \label{fig:single_vlm_results}
\end{figure}

Here, we present the main results from running the experiments discussed in Section~\ref{sec:vlm_experiments}. Readers may refer to \ref{sec:appB} for more detailed results. All reported metrics come from a single pass over the 100 held-out events, so run-to-run and sample-to-sample variation is not quantified. Differences of a few points between configurations should therefore be read as indicative rather than as established gaps. 
We start with Fig.~\ref{fig:single_vlm_results}, which reports conflict assessment and near-miss verification performance of single-VLM models against the panel’s review labels as the number of exemplars from the 200-event database varies. 

Zero-shot assessment is the weakest for almost all metrics and for each VLM tested. The best zero-shot configuration is InternVL3.5, at a recall of 0.54 and an F1 of 0.47.  Randomly drawn exemplars raise recall, but by producing more positive labels rather than better judgments: for Qwen3VL, recall reaches 0.85 while precision stays at 0.43 and kappa at 0.05, leaving agreement with the panel near chance. Similar exemplars from the designed retriever improve every evaluation metric for every model, and a single retrieved exemplar matches or exceeds the best random arm on almost every metric. Description quality follows the same pattern. Mean IMS rises from between 20 and 33 across the three VLMs under zero-shot prompting to between 58 and 64 with retrieved exemplars, while random exemplars reach only 21 to 42 and stay at poor alignment.

 Furthermore, Fig.~\ref{fig:single_vlm_results} allows us to compare the performance of single-VLM models. When given the same exemplars and the same domain grounding through prompts, the performance of Qwen3VL and InternVL3.5 seems to be aligned with each other. This can be attributed to the use of Qwen3 \citep{yang2025qwen3technicalreport} models as part of the InternVL3.5 language backbone.
\textbf{In general, the Qwen3VL model shows the best single-VLM retrieval-augmented conflict assessment performance.} While this model is outperformed by InternVL3.5 or Gemini-3.5 Flash in the zero-shot setting, it benefits most from the retriever. For Qwen3VL, recall and F1 rise from  0.29 and 0.35 under zero-shot prompting to 0.95 and  0.73 with three retrieved exemplars.
The Gemini-3.5 Flash model is more conservative, with higher precision and lower recall, and gains less from retrieval than the open-source models, which suggests proprietary models are less receptive to user instructions for this task. It nonetheless extracts some safety factors more accurately, including movement type (Fig.~\ref{fig:factor extraction}).

\begin{figure}[h]
    \centering
    \includegraphics[width=\linewidth]{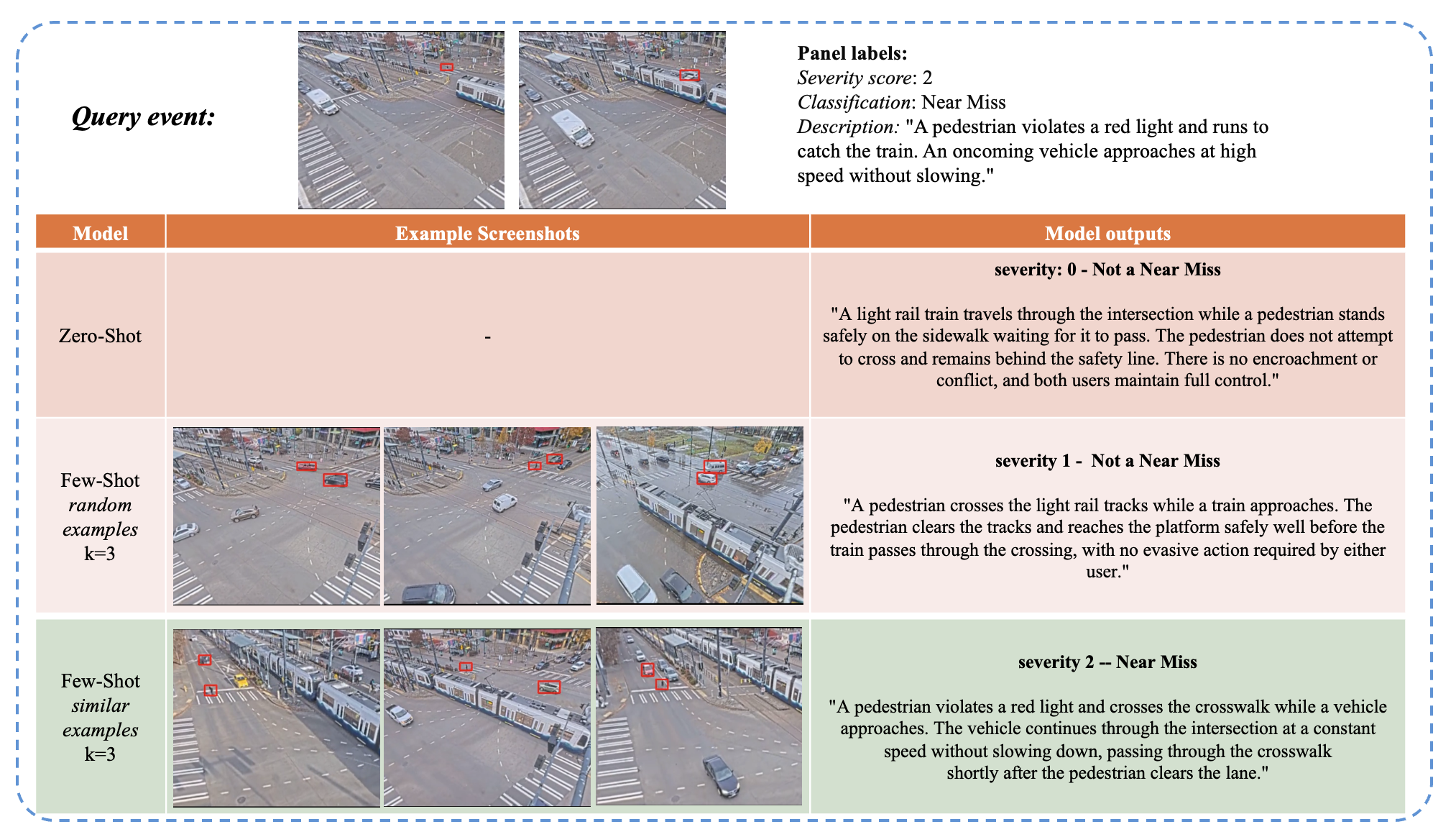}
    \caption{Assessment of one held-out event under zero-shot, random, and retrieval-based few-shot conditions ($k = 3$) by Gemini-3.5 Flash model. The model received exemplars as video clips and under structured CoT prompt.}
    \label{fig:sampleOutput}
\end{figure}

Fig.~\ref{fig:sampleOutput} shows what retrieval contributes on a single held-out event. The panel identified a pedestrian crossing against a red light to catch a train while an oncoming vehicle approached at high speed without slowing, and classified the event as a near miss. Both the zero-shot and random-exemplar settings misidentified the relevant interaction, treating the train as one of the involved users and concluding that the pedestrian was safely clear. Retrieval returned three events with the same interaction type, with two labeled as near misses, and all three contained a passing train, a feature absent from the metadata and therefore captured through the visual embedding. With these exemplars the model correctly identified the signal violation, the approaching vehicle, and its lack of deceleration, reproducing both the panel’s severity score and event description.

\subsubsection{Comparison against baselines}

\begin{figure}[h]
    \centering
    \includegraphics[width=1\linewidth]{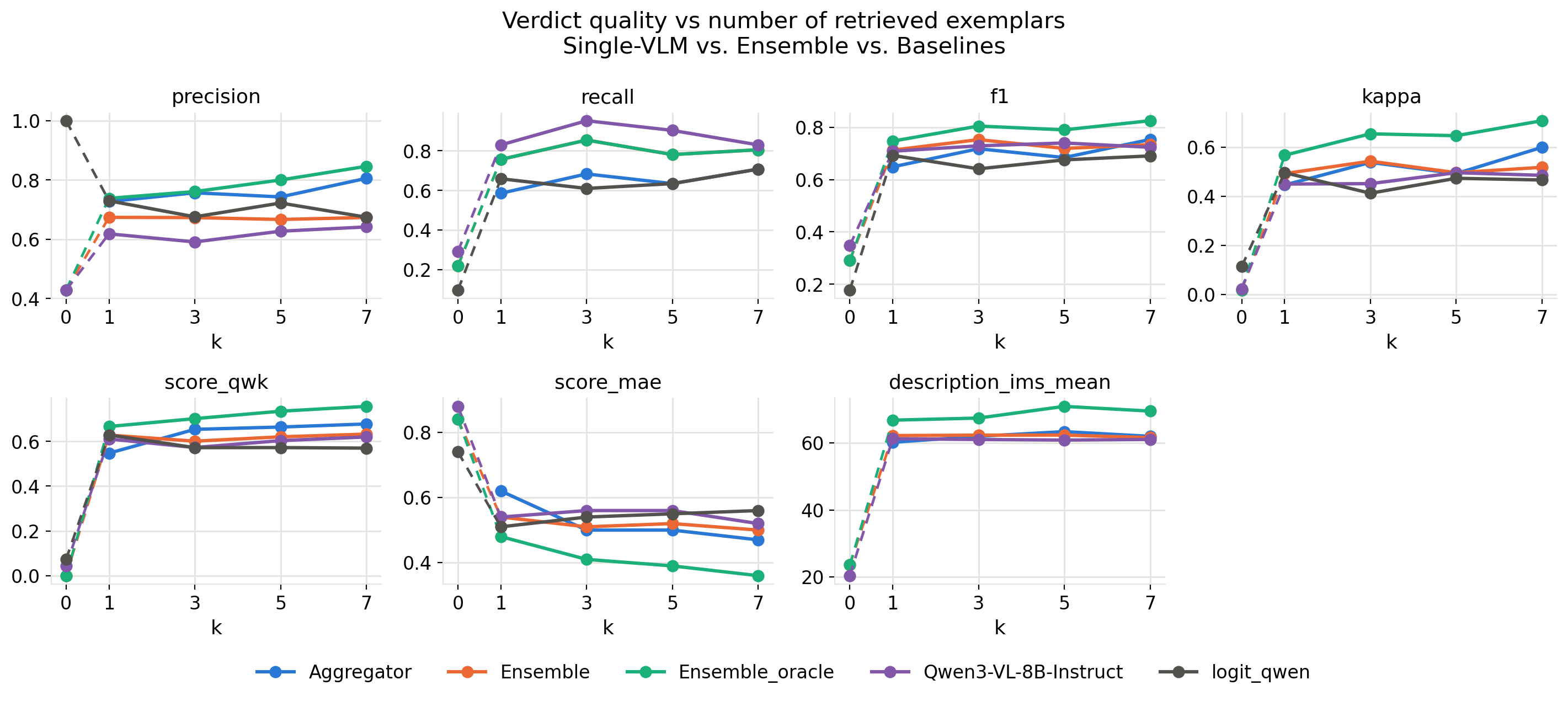}
    \caption{ Near-miss verification performance of Qwen3VL, baselines, and ensemble model over the number of exemplars for 100 held-out events}
    \label{fig:baseline_ensemble}
\end{figure}

\begin{figure}[h]
    \centering
    \includegraphics[width=1\linewidth]{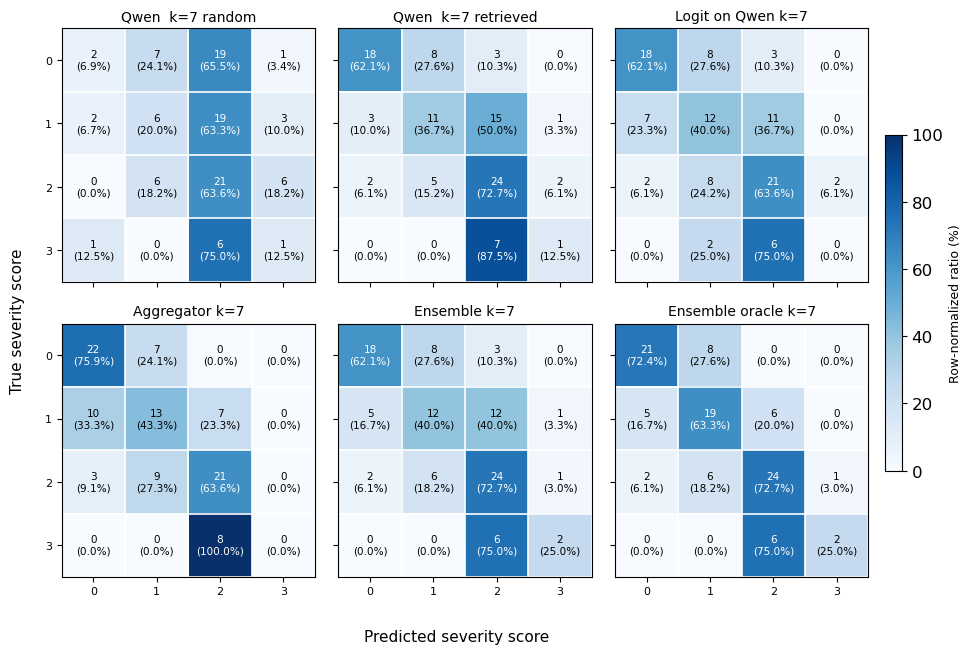}
    \caption{Confusion matrices for severity score prediction on the 100 held-out events, all at $k = 7$. Rows are the panel's consensus score, columns the model's prediction. 
    Cells give counts with row-normalised percentages.
    }
\label{fig:confusion_k7}
\end{figure}

Fig.~\ref{fig:baseline_ensemble} illustrates the performance of Qwen3VL, the strongest single-VLM model in Fig.~\ref{fig:single_vlm_results}, compared to two baseline models, the aggregator and the ordered logit from Section~\ref{sec:vlm_experiments}, and introduces the ensemble model to the comparison. Furthermore, Fig.~\ref{fig:confusion_k7} shows the confusion matrices for model designs at $k=7$.

One baseline is the exemplar-only aggregator, which applies the majority rule to each held-out event's retrieved neighbors' panel labels with no VLM in the loop. 
The comparison locates most of the pipeline's performance in the retriever, and sets the standard any VLM configuration must clear before its reasoning can be said to add value. At first glance, the aggregator outperforms or performs similarly to Qwen3VL in most metrics. However, Qwen3VL has an edge in recall and F1.

We further look at $k=7$, where the aggregator reaches higher precision and kappa by being systematically cautious, and Fig.~\ref{fig:confusion_k7} shows what that caution costs.

Of the 41 verified near-misses, it recovers 29 against Qwen's 34, and its errors rise where they matter most: twelve events the panel scored 2 are returned as 0 or 1, against seven for Qwen3VL. 
More tellingly, the aggregator never predicts severity 3, and all eight of the most serious events in the test set are returned as a 2, while still classified as near-misses. This is because a median over retrieved neighbors smooths toward what those neighbors commonly show, which may not be preferable when safety-critical events are concerned. Furthermore, severity 3 is under eight percent of the pool (15 of 200 events), and recovering the top of the scale needs exemplars that match the query closely, not events that are similar on average. Using the same exemplars, the VLM still assigns severity 3 to four events, which is why we favor it.

The other baseline is the logit model with Qwen3VL as its safety-factor extraction backbone, which performs better than logit models fed by Gemini-3.5 Flash or InternVL3.5 at most retrieval depths (see \ref{sec:appB}). Its verdict quality nonetheless sits below both the aggregator and the single-VLM model it draws its factors from: at $k=7$ it trails Qwen3VL on recall, 0.71 against 0.83, and by narrower margins on F1, $\kappa$, and QWK. 
Like the aggregator, the logit acts cautiously, paying for higher precision with twelve false negatives against Qwen’s seven, although its only inputs are the factors that same VLM extracted. Unlike the aggregator, it does predict a severity score of 3, for two events, both of which the panel scored 2.

\subsubsection{Ensemble model evaluation}

\begin{figure}
    \centering
    \includegraphics[width=1\linewidth]{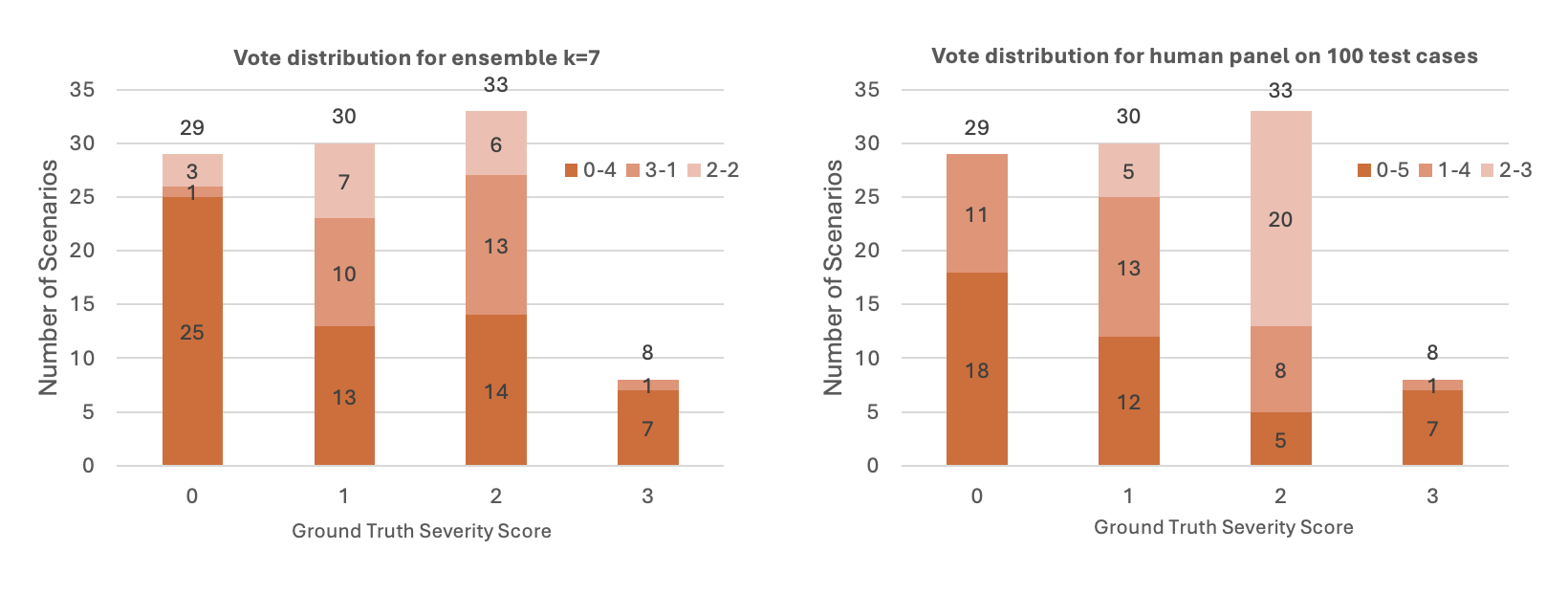}
    \caption{Near-miss vote splits among the four ensemble raters at $k = 7$ (left) and five panel members before adjudication (right), grouped by ground truth severity score. Bars show the disagreement among panel and ensemble voters for 100 test cases.}
\label{fig:vote_distribution}
\end{figure}

Figures~\ref{fig:baseline_ensemble} and~\ref{fig:confusion_k7} also place the proposed ensemble alongside the single-VLM Qwen3VL model and the two baselines. The ensemble was designed to (i) improve performance and (ii) enable a hybrid near-miss verification system. On the first goal the gain over the single-VLM model is modest: 
at $k=7$ the ensemble reaches Cohen's $\kappa$ of 0.52  against Qwen's 0.49 and raises precision from 0.64 to 0.67 while giving up little recall (0.80 against 0.83).
Combining raters with opposite error profiles, where the aggregator and Gemini-3.5 Flash are more conservative and cautious than Qwen3VL and InternVL3.5, moves the ensemble to an intermediate operating point, more sensitive than the aggregator and Gemini-3.5 Flash and more precise than InternVL3.5 and Qwen3VL. 
Therefore, without escalation, majority voting over four raters improves the verdict only slightly.
The second goal is where the ensemble earns its place. Fig.~\ref{fig:vote_distribution} shows that 16 of the 100 events draw a 2--2 tie on event classification at $k=7$, and the ties concentrate in the middle of the severity scale: only three of the 29 clear non-near-misses (panel score of 0) are contested, against 13 of the 63 events scored 1 or 2. 
On these 16 events, the automatic tie-breaking rule is correct six times. To estimate the value of escalation, we simulated expert review by replacing the ensemble outputs for tied events with the panel's final labels (see \emph{ensemble oracle} in Fig.~\ref{fig:confusion_k7}). Cohen's $\kappa$ then increases from 0.52 to 0.71 and F1 from 0.73 to 0.83, at 16\% of the human review effort that reviewing every event would require. 
Because the tie rule resolves to the unsafe side, all ties are called near-misses, so expert review can only ever remove false positives. Ensemble recall is therefore identical before and after escalation at 0.80, while false positives fall from 16 to 6 and precision rises from 0.67 to 0.85.

\begin{figure}
    \centering
    \includegraphics[width=1\linewidth]{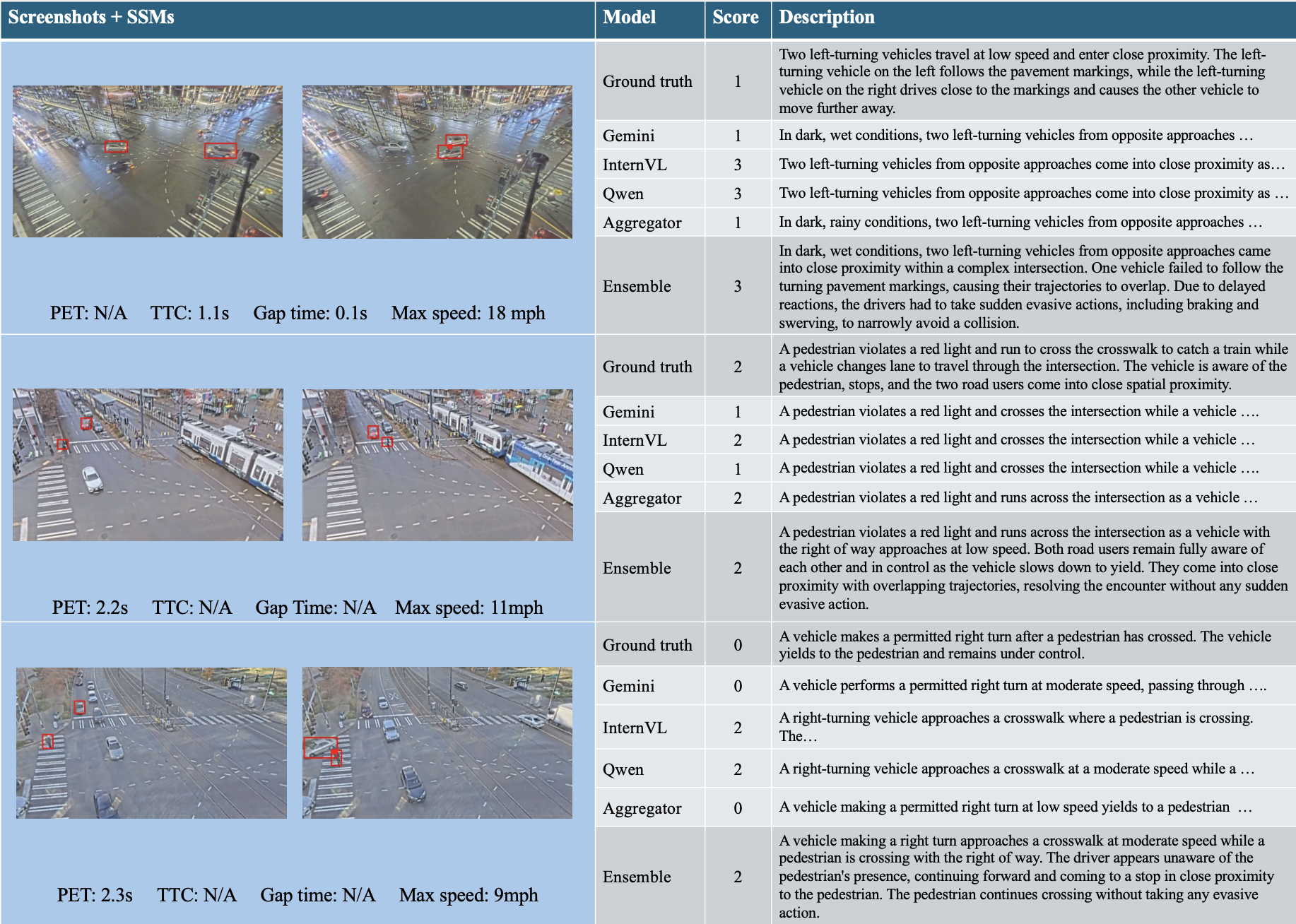}
    \caption{
    Descriptions and scores from the human panel, three single-VLM models, the aggregator, and the ensemble for three events drawing 2-2 votes at $k=7$. Ties resolve to the worse of the two contested middle scores, which protects recall at the cost of false alarms; escalation lets a reviewer correct them.
    }
    \label{fig:tie_examples}
\end{figure}

Fig.~\ref{fig:tie_examples} shows three contested events and illustrates how the rule behaves. In each case the four raters split two against two, and the aggregated score resolves to the higher of the two contested middle values: two left-turning vehicles in wet conditions, scored 1 by the panel, are returned as a 3, and a permitted right turn completed after the pedestrian had cleared, scored 0, is returned as a 2. Only the middle case, a red-light crossing that the panel scored 2, resolves correctly. 
Across the 16 ties, InternVL3.5 and Qwen3VL sit on the near-miss side 14 and 11 times, against 5 for the aggregator and 2 for Gemini-3.5 Flash. In 9 of the 16 cases, the two sensitive models form the near-miss side. This is a property of the design. With two sensitive raters, two cautious ones, and ties broken toward the more severe reading, a split between the two groups is always called a near-miss. That protects recall and costs precision, which the expert review then recovers.

%% file: sections/discussion.tex
\subsection{Main findings} 
\label{sec:main_findings}





Section~\ref{sec:results_assessment} and Table~\ref{table:full results} show that the best zero-shot configuration was InternVL3.5, at a recall of 0.54 and an F1 of 0.47.
For Qwen3VL, the strongest single-VLM configuration, recall and F1 rose from 0.3 and 0.35 under zero-shot prompting to 0.95 and 0.73 with three retrieved exemplars. Randomly selected exemplars reached 0.85, but did so by making the model indiscriminate and raising false positives. 
Compared to random exemplars, retrieved exemplars turned low score (QWK) and classification ($\kappa$) agreement and poor description alignment (IMS) into moderate agreement ($\kappa$ up to 0.50 and QWK up to 0.62) and good alignment (IMS up to 64 for InternVL3.5). Using an ordered logit for severity scoring improved precision over the single-VLM models but could not recover the recall gains from even random exemplars for Qwen3VL and InternVL3.5. 
The aggregator model matched or exceeded the single VLMs on most metrics but was considerably more conservative than InternVL3.5 and Qwen3VL, recovering fewer near-misses. 
The ensemble 
turned disagreement among the raters into a usable uncertainty signal. 
In a simulated escalation at seven exemplars that replaced the ensemble outputs for 16 tied events with the panel’s final labels, F1 reached 0.83 at a recall of 0.80, while reducing the human review effort by 84\%. 
This improves on the best single VLM’s F1 of 0.72 at the same depth, at a small cost in recall, 0.80 against 0.83, and yields fewer false positives.

The exemplar retriever used to support conflict assessment closes roughly two-thirds of the gap between random selection and the best exemplars available in the pool, and reliably recovers the interaction type of the query.
 Individual retrieved events may vary in assessed severity, but the aggregator's performance indicates that the severity of the retrieved set as a whole follows the query's. 
Although Fig.~\ref{fig:representationContributions} suggests that the text block alone can achieve similar results to all three blocks together, the example in Fig.~\ref{fig:sampleOutput} shows that the other blocks are still necessary to recover features absent from the metadata, such as the presence of light rails in the scene, which may cause unsafe behaviors from VRUs. 

Dynamic few-shot prompting supplies the domain expertise that general-purpose VLMs lack and fine-tuning on external data could not provide either. 
The models improve over randomly sampled exemplars at every exemplar count, showing that what helps is what the exemplars show rather than the extra context. Similar events demonstrate how the panel scored cases like the query, and they reduce both false positives and false negatives.
The results also indicate that proprietary VLMs may be less receptive to the provided instructions and more conservative in calling a less severe conflict a near-miss.
Disagreement across the four ensemble raters provided an informative signal for identifying escalation candidates, falling on events that were neither clearly severe nor clearly benign rather than at random. Vote disagreement appeared on 41 of the 100 held-out events, 36 of which the panel scored 1 or 2, the intermediate range where severity is least clear, and 16 of those were exact ties. 
Escalating only the ties concentrates review on those intermediate cases while leaving 84\% of candidates un-escalated. The simulated results show that escalation improves the precision of what reaches an analyst at no cost in recall, though it cannot recover a near-miss that all raters jointly miss.

Across models, events with severity 3 are rarely predicted: the aggregator never assigns it and the single VLM only assigns it four times (Fig.~\ref{fig:confusion_k7}). It is the rarest class in the reviewed pool, at 15 of 200 events; so retrieved exemplars seldom carry it and a model with no other source of domain knowledge has little to learn from it. Either a model trained on traffic safety data, discussed below, or a pool enriched with high-severity events through the review loop in Fig.~\ref{fig:framework} would change that.


\subsection{Study limitations and future directions}
\label{sec:limitations}

The three-stage framework is the contribution of this study, and the system evaluated above is one instantiation of it. While the results are promising, there are limitations that motivate four further research directions: generalizability 
, the use of general-purpose VLMs, the design of the ensemble, and separating annotation from classification.

\subsubsection{Generalizability}
The system was built and evaluated at a single intersection, and events from sites with different geometries and right-of-way rules were not available, so neither the robustness of the retriever nor the difference between the single-VLM and aggregator models could be tested across sites. Whether a reviewed set from one intersection is sufficient, or whether network-level operation would require a representative sample from each intersection under monitoring, remains an open question.

According to the results in Section~\ref{sec:retrieval}, the examples in Figs.~\ref{fig:sampleRetrieval} and~\ref{fig:sampleOutput}, and the performance of the aggregator model, the retriever appears to be working well, with limitations in what the video block can contribute. 
If expanding across intersections degrades retrieval quality,  the video block would most likely need to change.
This can be done with higher-resolution clips or an encoder that samples more frames, so video can better supply the conditions it captures such as complexity or evasive action.

A more substantial change is to stop comparing video embeddings and instead convert each clip into text, either an event description or the extracted safety factors, and compare that text, as in \citet{gan_case-based_2026}. The advantage is that it would compare events in the same space the label error uses. Retrieval quality is judged on the panel’s safety factors, but none of the three blocks compares events on those factors, whereas text generated from a clip could. That depends on what a model can generate before retrieval, and zero-shot descriptions and factor extraction were both poor here, though this may not hold for models trained on traffic safety data. This would change only how the video is represented, not the retrieval framework itself, so it could be tested with no change on the metadata or kinematics blocks.



\subsubsection{Using general-purpose VLMs}

Three limitations arise when general-purpose VLMs are used for conflict assessment: their limited improvement over a retrieval-only baseline, their lack of safety-domain training beyond the information provided in the prompt, and their uneven recovery of safety factors.


The first limitation is that the single-VLM model differs little from the aggregator on most metrics, raising the possibility that it reproduces retrieved exemplars rather than interpreting the query clip. We nevertheless prefer the single-VLM model because it produces fewer false negatives, assigns severity 3 where the aggregator never does, and generates descriptions specific to the event under review without relying entirely on the retrieved neighbors being comparable. Whether it can generalize to new sites remains untested, however, since the study considers only one intersection.
A multi-site evaluation could distinguish genuine generalization from exemplar reproduction: the VLM should outperform the aggregator on unseen sites if it reads the query and extrapolates from its exemplars rather than copying them.

The second limitation is that the models received no safety-domain training, which was outside the scope of this study. We are not aware of another dataset providing disagreement-corrected, expert-level annotations of monitoring footage for near-miss verification task.
 Nevertheless, related datasets could support future fine-tuning, including the WTS dataset from the AI City Challenge traffic-safety track \citep{kong_wts_2024, tang202610thaicitychallenge}, dashcam datasets from SHRP 2 and Nexar \citep{hankey_description_2016, shi_scvlm_2025, moura2025nexar, bhat_vlm-autodrive_2026}, and other traffic-safety datasets such as ROCO, the USDOT Intersection Safety Challenge dataset, and TU-DAT \citep{meng_roco_2023, usdot2025isc_stage1b, pradeep_kumar_tu-dat_2025}.
 Fine-tuning on these datasets and comparing the resulting model with the single-VLM and aggregator models in zero-shot and few-shot settings would show how much of the observed performance gap reflects limitations of general-purpose models rather than the task itself. It would also clarify whether improved factor extraction and event descriptions could provide a stronger representation for the retriever's video block. Training would not eliminate the need for retrieval, however, for the reasons discussed in Section~\ref{sec:framework}.

The third limitation is the uneven recovery of safety factors. Extraction was acceptable for most, but poor for evasive action, a critical indicator of near-misses. Although video-native  VLMs use temporal mechanisms to model dynamics across frames \citep{wang_vision-language_2026}, near-miss events often span less than 0.5~s, and detection of brief driving anomalies degrades sharply at low temporal resolution (e.g., at 1 fps versus 30 fps) \citep{bhat_vlm-autodrive_2026}. 
The vendor-generated clips in our dataset have a resolution of 640~$\times$~360 pixels and a frame rate of approximately 8--10~fps, and are fed to single-VLMs at 2 fps; so a brief braking or swerving maneuver may fall entirely between sampled frames. 
In preliminary tests not reported here, no higher frame rate improved evasive-action detection without degrading performance on other factors or substantially raising token counts.
Two remedies warrant further investigation. On the model side, temporal modules, such as a coupled LLM--LSTM architecture, could be incorporated during fine-tuning \citep{wang_drpvlm_2026}. On the data side, vendors could provide higher-frame-rate clips or evasive-action proxies, such as the Deceleration Rate to Avoid a Crash (DRAC) \citep{fu_comparison_2021, wang_review_2021} or jerk profiles \citep{tarko_guidelines_2023}, so that evasive action need not be inferred solely from low-resolution pixels.

\subsubsection{Ensemble design}

The ensemble reported here is a proof of concept rather than a finished component. Designing a multi-agent system (MAS) to perform collaborative conflict scoring and captioning raises two questions: one on model selection and ensemble formation, and the other on vote aggregation and resolution of disagreements.


In general, an MAS can vary its raters along several axes: architecture, the material they were fine-tuned on, the exemplars each is given, and the inter-agent interaction mechanism applied before the judgment rule. The design in this work varies only the first, using three different VLMs and one non-generative rule-based aggregator. All four judged events independently on the same exemplars, without interaction or debate, and none of the VLMs had been trained for traffic safety. Two choices limit that diversity further. Qwen3VL and InternVL3.5 partially share the same language backbone, and were deliberately included together to raise sensitivity and protect recall. All four raters also saw the same exemplars at each $k$, which keeps the single-VLM, baseline, and ensemble comparisons controlled. One alternative is to draw each rater’s $k$ from a larger retrieved pool, adding exemplar diversity to model diversity.

When an ensemble is formed, the next step is to decide how judgments should be aggregated, adjudicated, and escalated. 
As discussed in Section~\ref{sec:ensemble_lit}, disagreement can carry perspectival information, so a well-designed adjudicator would recover a correct minority or quantify uncertainty before an event reaches a human.
The majority vote presented in this paper resolves 2--2 ties toward the more severe reading and escalates them to a human reviewer.
 However, an outvoted rater never changes the outcome, and partial disagreements (3--1 votes) are settled without review. Routing every non-unanimous event to a reviewer would close that gap. However, it would increase the human effort substantially, which defeats the purpose of the system, so what is missing is automated screening of disagreement at every level.

The obvious remedy, an LLM-as-judge, shares the raters’ blind spots and cannot be trusted with a safety-critical call unless it is fine-tuned for the task or made to inspect the reasoning behind each vote rather than the final outputs alone, as in AgentAuditor \citep{yang2026auditingmultiagentllmreasoning}. The adjudicator also need not be another VLM. Minority Sentinel \citep{he2026minoritysentineloverturnmajority} trains a non-LLM classifier on rater debates, which needs far less labeled data than fine-tuning a judge and is cognitively orthogonal to the raters it judges. 
The escalation decision can be facilitated through ambiguity-aware or perspective-aware evaluation frameworks \citep{basile-2021-disagreement}. One way is to estimate each rater’s reliability from its labeling pattern based on STABLEVAL \citep{bonagiri2026stableval} and assign every event an ambiguity score. Events could then be ranked by that score and escalated until the reviewers’ capacity is reached, rather than escalating only exact ties.

\subsubsection{Separating annotation from classification}
General-purpose VLMs are not typically strongest at fine-grained classification, and available datasets tend to emphasize descriptive annotation and captioning rather than graded severity assessment. In the framework reported here, the ensemble produces the description, the safety factors, and the severity score together, so the step that settles the verdict is a black box. Separating severity scoring from the other tasks can add interpretability and lead to stronger classification results.

Consequently, the framework introduced here can be used to improve the data by extracting safety factors and writing event descriptions for each SSM-based candidate, rather than to assess risk itself. A separate model can then score severity and distinguish near-misses from false alarms. One route is a learning-based classifier over the video, such as a CNN--LSTM or a contrastive model \citep{Jaradat2025, shi_scvlm_2025}. 
The other takes the extracted factors and surrogate measures as its only inputs, allowing more advanced ordered logit models than our baseline \citep{nasri2022pedestrian, Islam_Abdel-Aty_Goswamy_Abdelraouf_Zheng_2023, yousfi_temporal_2026}, random forest or XGBoost \citep{sengupta_evaluating_2024}, or an LLM given structured input. 
This would also allow the scoring step to be explained through odds ratios or SHAP values. 
Escalation would still be retained, but human review would be triggered by disagreement about the extracted factors or event description rather than about the near-miss verdict itself.

%% file: sections/conclusion.tex
This paper proposed a retrieval-augmented, VLM-based verification framework for near-miss identification, which grounds automated judgment in expert-reviewed events and confines expert reviews to the events on which that judgment is least reliable. The framework has three parts. The first is a set of events reviewed by human experts. The second is an exemplar retriever that combines vendor-generated videos, event metadata, and kinematic representations through tunable weights to supply comparable reviewed events at query time. The third is an ensemble consisting of three VLMs and a rule-based aggregator that scores an event from the labels of its retrieved neighbors alone. 
The four verdicts are combined by majority vote, and because the judgment is high-stakes, 2--2 ties are resolved toward the more severe reading and escalated for expert review. 
 
Our experiments showed that retrieval closes roughly two-thirds of the gap between random selection and the best exemplars available in the pool, and reliably recovers the interaction type. 
Retrieved exemplars improved conflict assessment over both zero-shot prompting and randomly drawn exemplars for every VLM tested. 
The strongest zero-shot configuration reached a recall of 0.54 and an F1 of 0.47, while the best model with retrieval (Qwen3VL) reached 0.95 and 0.73 and lifted agreement with the panel to moderate levels. 
The ensemble and escalation produced a more balanced operating point than any single model. At seven exemplars, the framework reached an F1 of 0.83 and a recall of 0.80, and reduced the human review effort by 84\%. 

The three part design of the proposed AI-based framework is general, while the implementation reported here is tailored to the dataset we have collected. The retrieval database encodes one agency’s definitions and criteria, which another agency may set differently. A detection system built on other sensing, such as a LiDAR-based system that reports user trajectories \citep{barbour2025laddms}, would supply different inputs, so the blocks would have to be redefined even though the three parts would stay unchanged. In addition, although implemented here for traffic safety, the proposed framework may be used (with proper modifications) to reduce the need for human annotation on subjective tasks in other domains.

Several limitations exist in the current work, as discussed in Section~\ref{sec:limitations}, which point to future research directions. 
All events came from a single intersection, so the retriever and the models' agreement with the panel remain to be tested across sites, geometries, and detection platforms. 
The VLMs were general-purpose, received no safety-domain training, and struggled with brief dynamic cues such as evasive action. 
Foundational VLMs fine-tuned on traffic safety data may close part of that gap.
Finally, the ensemble relied on a simple majority vote that cannot recover a correct minority and escalates only exact ties. A more advanced multi-agent system with higher model diversity, interaction among agents, and adjudication methods that screen disagreement at every level is a promising direction for future work.

%% file: sections/acknowledgements.tex
\section*{CRediT authorship contribution statement}
\textbf{Soheil Keshavarz}: Conceptualization, Methodology, Software, Formal analysis, Investigation, Data curation, Visualization, Writing – original draft, Writing – review \& editing. \textbf{Brian Yang}: Investigation, Data curation, Visualization, Writing – original draft. \textbf{Bart G. Treece}: Resources, Funding acquisition, Writing – review \& editing. \textbf{Xuegang (Jeff) Ban}: Conceptualization, Methodology, Data curation, Supervision, Resources, Funding acquisition,  Writing – review \& editing.

\section*{Declaration of competing interests}
The authors declare that they have no known competing financial interests or personal relationships that could have appeared to influence the work reported in this paper.

\section*{Data availability}
The data used in this study are not publicly available. They may be made available from the corresponding author on reasonable request, subject to the permission of the data providers. The code implementing the framework will be made available upon the publication of the manuscript.

\section*{Acknowledgments}
The authors thank Dan Work and Junyi Ji from Vanderbilt University for their feedback during the preparation of this work, and also thank iUTS lab members from the University of Washington for serving as reviewers on the annotation panel that produced the ground-truth labels. Staff and managers from Sound Transit, the Seattle Department of Transportation, Parametrix, and the video-analytics vendor provided data and valuable input, which is greatly appreciated. This research was partially supported by Sound Transit under a SMART grant from the US Department of Transportation (USDOT). Any opinions, findings, conclusions, or recommendations expressed in this paper are those of the authors and do not necessarily reflect the views of Sound Transit or USDOT.

\section*{Declaration of generative AI and AI-assisted technologies in the writing process}
Claude Code was used in order to refine text, assist with code, and brainstorm methodological alternatives. The authors reviewed and edited the content as needed and take full responsibility for the content of the published article.

%% file: sections/appendix_prompts.tex
\begin{prompt}[h]
\begin{scriptsize}
\noindent\fcolorbox{black}{cyan!30}{%
    \begin{minipage}{\textwidth}
        {\ttfamily\textbf{ROLE:} You are a trained traffic safety reviewer. An AI video analytics system has flagged a conflict between two road users at a signalized intersection as a near-miss. Your job is to verify whether the detected scene contains a genuine near-miss, reproducing the judgment of a trained review panel. For each event you receive camera footage of the flagged conflict and the surrogate safety measures (SSMs) the AI system recorded. \\

        \textbf{DEFINITIONS:}
        \begin{itemize}[topsep=0pt, partopsep=0pt,noitemsep, leftmargin=*]
            \item \textbf{Conflicts}: A close interaction between two or more road users in which there is a risk of collision if their movements in time and space remain unchanged.
          \item \textbf{Near Miss}: A severe conflict — a "close call". Severity has two dimensions, judged together: the likelihood a collision occurs, and the injury risk if it did. Evasive actions are classic indicators of near-misses but they are not necessary: an event can qualify if a small difference in timing, speed, or path would have produced a collision.
        \end{itemize}
        Content the panel mentions and the prediction omits counts as wrong. Judge meaning, not wording: different phrasing that preserves the same safety-relevant content is not a penalty. \newline

        \textbf{SEVERITY\_SCALE:}
        \begin{enumerate}[label=, noitemsep,topsep=0pt, partopsep=0pt]
            \item 0 — no risk
            \item 1 — minimal risk
            \item 2 — significant risk
            \item3 — extremely high risk and a close call
        \end{enumerate}
        Scores 2 and 3 are verified near-misses; 0 and 1 are not. \newline

        \textbf{SAFETY\_FACTORS:}
        \begin{itemize}[topsep=0pt, partopsep=0pt,noitemsep, leftmargin=*,after={\vspace{\baselineskip}}]
            \item \textbf{PROXIMITY} Spatial and temporal closeness of the users. The SSMs characterize measurable proximity, but also judge perceived closeness to collision given paths, speeds, and whether users stayed in control.

            \item \textbf{ENCROACHMENT} Overlap of the users' trajectories in time and space. Users in different lanes, or whose paths never overlap enough to require a change in speed or path, are likely no or minimal risk. At higher speeds users need greater separation. Look specifically at where each path ends: two vehicles that merge into the same outgoing approach do overlap, unlike a turn that ends in its own separate lane.
            
            \item \textbf{SPEED} Higher impact speed means greater injury severity. For vehicle-pedestrian crashes, risk of severe injury is about 50\% at 31 mph versus 10\% at 16 mph.
            
            \item \textbf{USER\_INVOLVEMENT} Presence of VRUs (pedestrians, cyclists, scooters) or vehicle classes such as articulated trucks inherently raises potential injury risk and therefore may increase the likelihood that a conflict is classified as a near-miss.
            
            \item \textbf{EVASIVE\_ACTION} A sudden, urgent change of motion to avoid a collision: hard braking or swerving by a driver, or a VRU abruptly stopping, accelerating, or changing direction. What matters is the change --- a pedestrian already running before the other user approached is not evasive, but one who starts running or speeds up partway across is. Routine slowing or a planned stop is not evasive action; it is proper control.
            
            \item \textbf{AWARENESS\_AND\_CONTROL} Whether users appear to be paying attention, are aware of each other, and maintain proper control throughout. Lack of awareness by at least one user may produce delayed reactions and close proximity.
            
            \item \textbf{TRAFFIC\_VIOLATION} Red-light running by a vehicle or VRU. Only signal violations count here --- a failure to yield is NOT a traffic violation for this purpose, because from camera footage it is usually impossible to separate an actual right-of-way violation from merely assertive driving.
            
            \item \textbf{RIGHT\_OF\_WAY} Who was entitled to proceed. Rated as \texttt{priority}, and it also sets up how you read yielding behaviour. At this intersection: right-turning vehicles must yield to crossing users; all left turns are protected, so a left-turning vehicle on its arrow has priority over a pedestrian in its path --- that pedestrian is crossing against the signal; a through vehicle on green has priority over a pedestrian crossing against the signal. A late yield, or a failure to yield that the user with the right of way notices only late, at close range, or at high speed, can force them into an evasive action.
            
            \item \textbf{COMPLEXITY} Cognitive and operational effort the situation demands. More complex scenes lengthen reaction times. Examples: three or more involved users; obstructed sight lines, such as a left-turning driver and a crossing VRU in the same intersection leg who cannot see each other past vehicles queued at the stop bar; a VRU crossing outside the expected path such as mid-intersection; or a user crossing several lanes and interacting with more than one vehicle.
            
            \item \textbf{ENVIRONMENT} Weather and lighting conditions can affect user awareness, visibility, and vehicle control. A conflict in dry daytime conditions carries lower risk than the same conflict on a rainy night.
        \end{itemize} 
        }
    \end{minipage}
}
\caption{Base system instruction.}\label{prompt:base}
\end{scriptsize}
\end{prompt}

\begin{prompt}
\begin{scriptsize}
\noindent\fcolorbox{black}{cyan!30}{%
    \begin{minipage}{\textwidth}
        {\ttfamily
            \textbf{TASK:} Assess in three stages.
            \begin{enumerate}[topsep=0pt, partopsep=0pt, noitemsep, leftmargin=*,label=,after={\vspace{\baselineskip}}]
                \item First, identify the two marked users: what class each one is, and what movement each makes through the intersection.
                \item Second, read the scene as a whole before coding anything --- which safety factors are in play here and how they interact in this particular situation. Judge them together, not one at a time.
                \item Third, fill the output fields in the order listed: the factors one by one, then the description, then the severity score and its classification. The score must follow from the factors you rated --- do not settle on a score first and fit the factors to it.
            \end{enumerate}

            \textbf{FACTOR\_CODING:} Rate each factor from its definition in \textbf{SAFETY\_FACTORS}. The notes here fix the coding, not the meaning: 1 = present, 0 = absent, except where noted.
            \begin{description}[style=multiline, leftmargin=4.2cm, nosep, labelindent=1em, font=\ttfamily,after={\vspace{\baselineskip}}]
                \item[conflict\_type] the movements of the two marked users in the red boxes, chosen from exactly this list:
                \begin{itemize}[nosep, leftmargin=2cm, label={}]
                    \item V through -- VRU
                    \item V right turn -- VRU
                    \item V left turn -- VRU
                    \item V through -- V right turn
                    \item V through -- V left turn
                    \item V right turn -- V left turn
                    \item V left turn -- V left turn
                    \item VRU mid intersection
                \end{itemize}
                Describe that pair, not some other interaction in the frame. Check where each path starts and ends before choosing.

                \item[proximity] 1 = the users came dangerously close in time and space

                \item[encroachment] 1 = their trajectories overlapped

                \item[vru\_involved] 1 = a vulnerable road user (pedestrian, cyclist, scooter rider) was involved. When this is 1, the injury-risk dimension is elevated even at low speed --- weigh the severity score upward accordingly.

                \item[evasive\_action] 1 = a sudden avoidance maneuver occurred

                \item[awareness\_and\_control] 1 = both users appeared aware of each other and in control, without careless actions

                \item[priority] which user had the right of way, from the rules in \texttt{<right\_of\_way>}:
                \begin{itemize}[nosep, leftmargin=2cm, label={}]
                    \item "v" \ = the vehicle --- a through movement on green, or a left turn on its arrow
                    \item "vru" = the VRU --- a right-turning vehicle must yield to crossing users
                    \item "N/A" = no VRU involved
                \end{itemize}

                \item[traffic\_violation] 1 = a red-light violation occurred. Signal violations only --- a failure to yield does not count, however assertive it looked. The signal head is usually not legible from this camera, so read it off priority instead: typically a VRU who entered the path of a movement that held the right of way was crossing against their own signal.

                \item[complexity] 1 = complex scene (3+ involved users, obstructed sight lines, unexpected path)

                \item[light\_conditions] 0 = night, 1 = dusk/dawn/mixed, 2 = cloudy daylight, 3 = bright daylight

                \item[pavement] 0 = dry, 1 = wet

            \end{description}

            \noindent
            awareness\_and\_control is reversed relative to the others: 1 indicates a safer event.\newline

            \textbf{OUTPUT\_FORMAT:}

            \noindent
            Respond only with a valid JSON object. No prose, no markdown, no text outside the JSON. Emit the keys in exactly this order --- the factor ratings must come before the judgment they support.\\[0.5em]
            \{\\
            \hspace*{1em}"conflict\_type":\hspace{2em}"<one value from the list above, verbatim>",\\
            \hspace*{1em}"proximity":\hspace{3.6em}<int 0-1>,\\
            \hspace*{1em}"encroachment":\hspace{2.4em}<int 0-1>,\\
            \hspace*{1em}"vru\_involved":\hspace{2.4em}<int 0-1>,\\
            \hspace*{1em}"evasive\_action":\hspace{1.8em}<int 0-1>,\\
            \hspace*{1em}"awareness\_and\_control":\hspace{0.6em}<int 0-1>,\\
            \hspace*{1em}"priority":\hspace{3.9em}"v" $\vert$ "vru" $\vert$ "N/A",\\
            \hspace*{1em}"traffic\_violation":\hspace{1.2em}<int 0-1>,\\
            \hspace*{1em}"complexity":\hspace{2.7em}<int 0-1>,\\
            \hspace*{1em}"light\_conditions":\hspace{1.5em}<int 0-3>,\\
            \hspace*{1em}"pavement":\hspace{3.6em}<int 0-1>,\\
            \hspace*{1em}"description": "2-4 sentences: the two marked users, and in a complex scene any other user taking part in the same interaction; their movements and the lanes they end in; any signal violation; who yielded and any evasive action; awareness and control; how close they came and how it resolved. Use words for speed and closeness (e.g., low speed, close proximity), not the measured values.",\\
            \hspace*{1em}"score":\hspace{4.2em}<int 0-3>,\\
            \hspace*{1em}"classification":\hspace{1.8em}"Near Miss" or "Not a Near Miss",\\
            \hspace*{1em}"confidence":\hspace{2.7em}<float 0.0-1.0>\\
            \}\\[0.5em]
            Use the exact strings ``Near Miss'' and ``Not a Near Miss''. The classification must follow the score: 0 or 1 gives ``Not a Near Miss'', 2 or 3 gives ``Near Miss''. Confidence is how much of your judgment sits on the score you chose, given the other scores you considered. For example, if it is a close call between 1 and 2 and you lean 60/40 toward 2, the score is 2 and the confidence is 0.6.
        }
    \end{minipage}
}
    \caption{Chain-of-thought system instruction.}\label{prompt:cot}
\end{scriptsize}
\end{prompt}

\begin{prompt}[h]
\begin{scriptsize}
\noindent\fcolorbox{black}{cyan!30}{%
\begin{minipage}{\textwidth} {\ttfamily

        \textbf{INPUT:} You receive several reference events, then the event to assess. Each arrives as its camera footage followed by a block: \textbf{REFERENCE} for a reference, \textbf{EVENT} for the one you must assess. The \textbf{EVENT} block always comes last. \newline

        A \textbf{REFERENCE} holds the same \textbf{FOOTAGE} and \textbf{METRICS} as the event, plus \textbf{PANEL\_ASSESSMENT} — the review panel's own verdict on it, in the same fields and the same coding you are asked to produce. References show how this panel applies the severity scale to events of this kind. They are not the event you are judging, and their scores are not a target to match: assess the event on what you observe in its own footage. \newline

        \textbf{FOOTAGE:} Footage from a fixed infrastructure camera containing the flagged conflict. The two road users the system identified as involved are marked and tracked with red bounding boxes. Users outside the red boxes matter only if they are themselves at risk or add hazard for the marked pair; when they are, they count toward scene complexity. \newline
        
        This field states the form that event's footage was sent in: a clip of a given duration, or a number of still frames sampled at a given interval. References and the event to assess may differ on this. \newline

        \textbf{METRICS:} SSMs are physical measurements that guide your reading of proximity and severity. A short PET, TTC, or gap time, or a higher max speed, indicates closer spatiotemporal proximity. They alone do not decide the outcome: users on separate paths who stay aware and in control can be low risk despite a critical SSM, while an event with a mild SSM can still be a near-miss if the injury risk is high --- a pedestrian and a heavy vehicle, for instance.

\begin{enumerate}[noitemsep]

\item \textbf{PET} Post-encroachment time (s): the time difference between the time the first user leaves the conflict point and the actual arrival time of the second user to that point.

\item \textbf{TTC} Time-to-collision (s): time until collision if both users continue at present speeds on the same path. Minimum over the interaction is reported.

\item \textbf{GAP\_TIME} Time lapse between completion of encroachment by a road user and the arrival time of crossing vehicles if they continue with the same speed and path (s).

\item \textbf{MAX\_SPEED} Maximum speed reported for any of the road users involved in the event (mph).

\end{enumerate}

An SSM is reported only when that measure is what flagged the event; ``N/A'' means that channel did not cross its threshold, not that measurement failed.

        } \end{minipage}
}
\caption{Few-shot system instruction.}\label{prompt:few-shot}
\end{scriptsize}
\end{prompt}

\begin{prompt}[h]
\begin{scriptsize}
\noindent\fcolorbox{black}{cyan!30}{%
\begin{minipage}{\textwidth} {\ttfamily

        \textbf{ROLE:} You combine several descriptions of traffic conflicts into one description, consistent with a set of aggregated safety factors you are given. \newline

        \textbf{NEAR\_MISS:} A traffic conflict is an interaction in which road users are at risk of collision. A near miss is a severe conflict — a "close call" with relatively high likelihood of collision and injury, depending on scene context. \newline

        \textbf{SEVERITY\_SCALE:}
        \begin{enumerate}[label=, noitemsep,topsep=0pt, partopsep=0pt]
            \item 0 — no risk
            \item 1 — minimal risk
            \item 2 — significant risk
            \item3 — extremely high risk and a close call
        \end{enumerate}
        Scores 2 and 3 are verified near-misses; 0 and 1 are not. \newline

        \textbf{SAFETY\_FACTORS}
        \begin{enumerate}[noitemsep,label=*, topsep=0pt,after={\vspace{\baselineskip}}]
\item \textbf{CONFLICT\_TYPE} The two marked users and the movement each makes through the intersection.

\item \textbf{PROXIMITY} 1 = the users came dangerously close in time and space.

\item \textbf{ENCROACHMENT} 1 = their trajectories overlapped.

\item \textbf{VRU\_INVOLVED} 1 = a vulnerable road user (pedestrian, cyclist, scooter rider) was involved.

\item \textbf{EVASIVE\_ACTION} 1 = a sudden avoidance maneuver occurred such as hard braking.

\item \textbf{AWARENESS\_AND\_CONTROL} 1 = both users appeared aware of each other and in control, without careless actions. Reversed relative to the others: 1 is the safer event.

\item \textbf{PRIORITY} Which user held the right of way: ``v'' the vehicle, ``vru'' the VRU, ``N/A'' no VRU involved.

\item \textbf{TRAFFIC\_VIOLATION} 1 = a red-light violation occurred. Signal violations only; a failure to yield does not count.

\item \textbf{COMPLEXITY} 1 = complex scene: three or more involved users, obstructed sight lines, or an unexpected path.

\item \textbf{LIGHT\_CONDITIONS} 0 = night, 1 = dusk/dawn/mixed, 2 = cloudy daylight, 3 = bright daylight.

\item \textbf{PAVEMENT} 0 = dry, 1 = wet.

\end{enumerate}

        \textbf{INPUT:} You receive two things.
\begin{enumerate}[noitemsep, topsep=0pt]
\item An aggregated factor set: a rating for each safety factor above, plus a severity score on the 0-3 scale above. This is the settled verdict. It constrains what you may write; it is not material to be recited.
\item Several descriptions. They are either similar events described by one observer, or one event described by several similar observers. Either way each was written from a different factor reading, which is why they will not agree in every detail.
\end{enumerate}

        \textbf{TASK:} Write one description of a single scene, consistent with the aggregated factor set.\newline

Every factor you were given is a fact about the scene. They are a CONSTRAINT on your text, never content for it: the requirement is that your text does not CONTRADICT any of them — not that it mentions any of them.

\begin{itemize}[noitemsep, topsep=0pt]
  \item Write nothing that disagrees with a factor value. If awareness\_and\_control is 0, do not describe both users as attentive and in control. If priority is "vru", do not write the vehicle as having the right of way. If evasive\_action is 0, do not describe a user braking, swerving, or stopping to avoid the other.
  \item Take your content ONLY from the descriptions. A factor the descriptions leave unmentioned stays unmentioned: if light\_conditions is 2 and no description mentions the light, say nothing about the light. The same goes for pavement, and for every other factor.
  \item Read the finished text back against the factor set and check for contradictions.
  \item It must also read as the severity score says. A score of 0 or 1 should not read alarming, and a score of 2 or 3 should not read routine.
\end{itemize}

Where the descriptions disagree with each other, follow the factors. Where a description itself expresses uncertainty, you may keep that uncertainty — but never hedge merely because the sources differ, since that disagreement is already settled in the factors. \newline

        \textbf{STYLE:} Plain declarative sentences describing what happened, in the same register as the descriptions you are given. Describe only the scene — no preamble, and no reference to the sources or to how they were combined. \newline

2-4 sentences drawn from the descriptions, covering what they establish and no more: the two marked users, and in a complex scene any other user taking part in the same interaction; their movements and the lanes they end in; any signal violation; who yielded and any evasive action; awareness and control; how close they came and how it resolved. This is a list of what may belong, not a checklist to satisfy. Use words for speed and closeness (e.g., low speed, close proximity), not measured values. \newline

\textbf{OUTPUT\_FORMAT:} Respond only with a valid JSON object. No prose, no markdown, no text outside the JSON.\newline
\{\\
    \hspace*{1em}"description":\hspace{2em}"<2-4 sentences>",\\
\}
        } \end{minipage}
}
\caption{Aggregator system instruction.}
\label{prompt:aggregator}
\end{scriptsize}
\end{prompt}

%% file: sections/appendix_results.tex

\begin{figure}[h]
    \centering
    \includegraphics[width=1\linewidth]{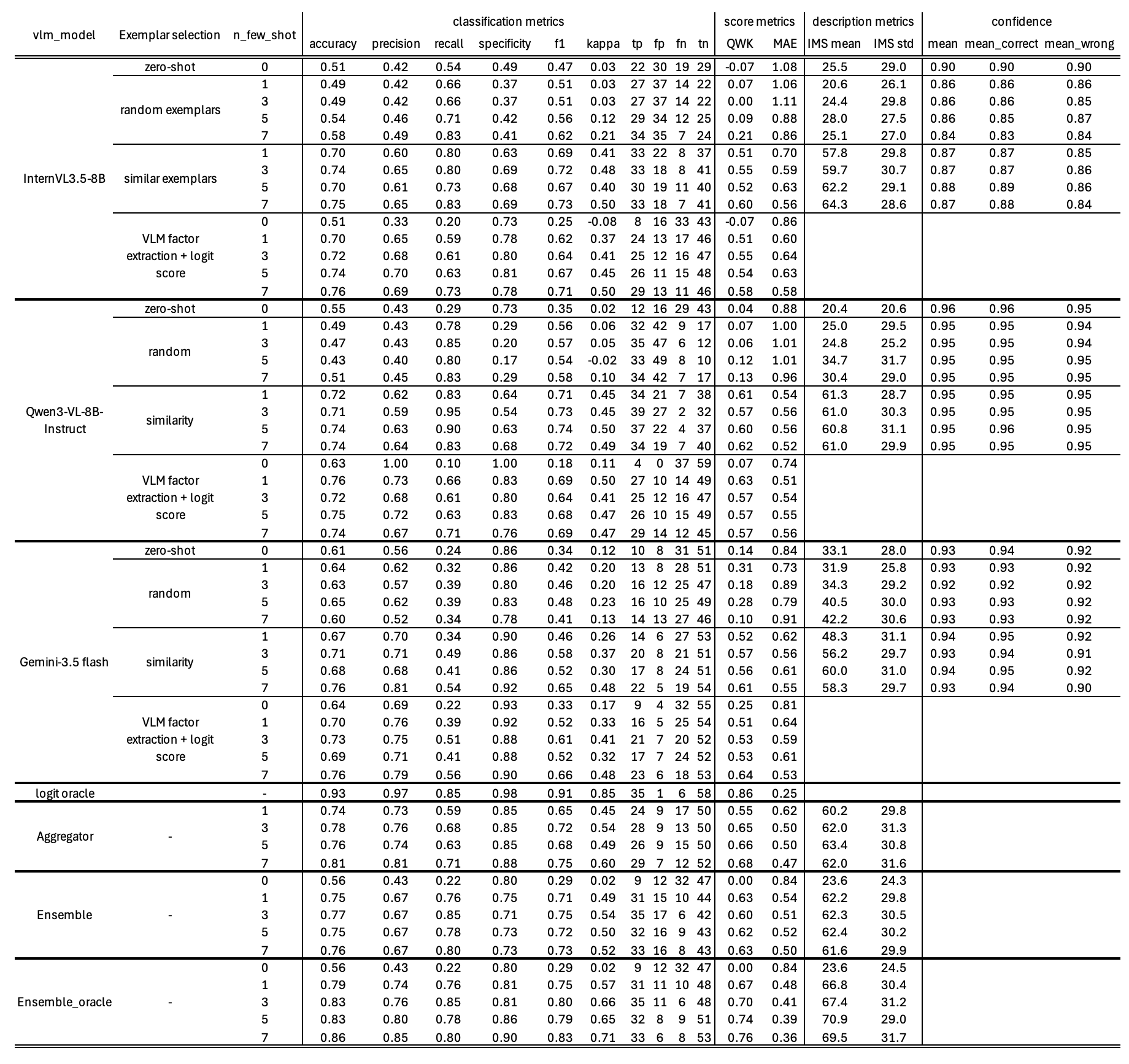}
    \caption{Detailed near-miss verification performance for all model
configurations and numbers of retrieved exemplars on the 100-event
held-out set. }
    \label{table:full results}
\end{figure}

\begin{figure}
    \centering
    \includegraphics[angle=90, width=0.6\linewidth]{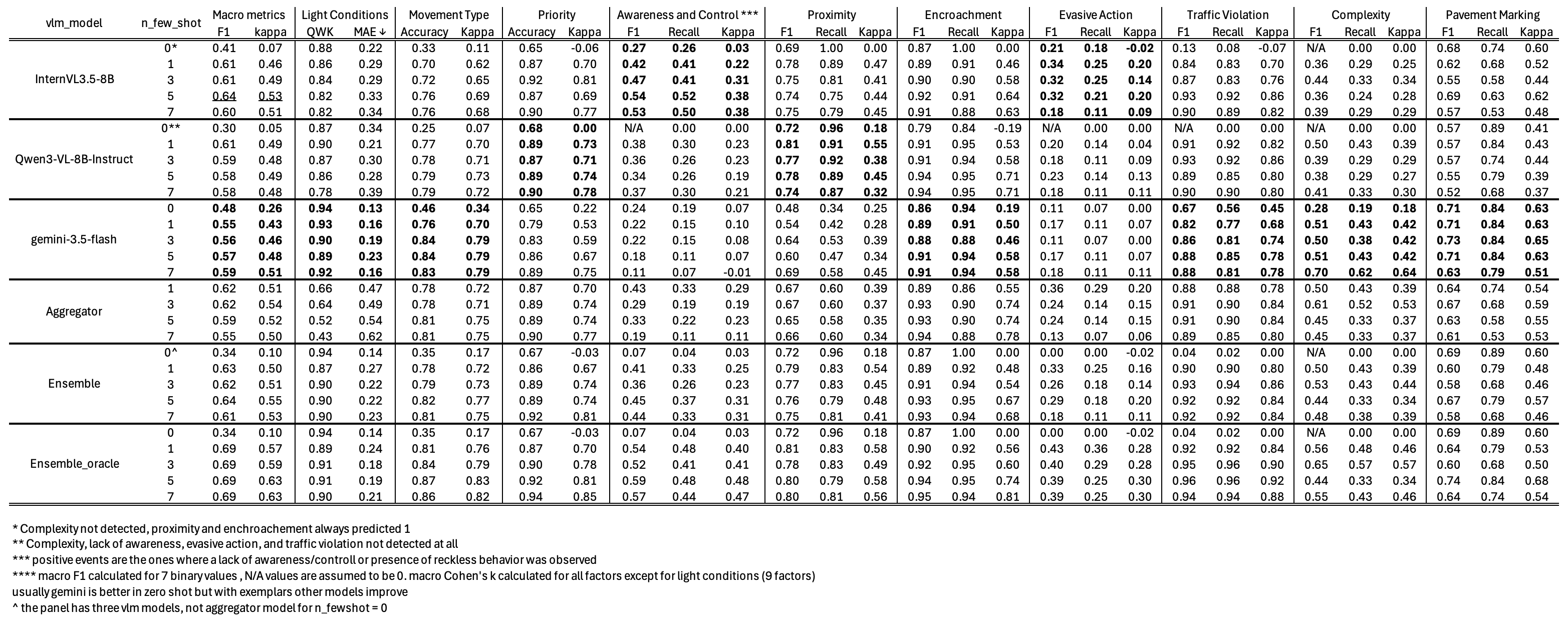}
    \caption{Safety-factor extraction performance for the VLM, aggregator,
ensemble, and oracle configurations across retrieval depths.}
    \label{fig:factor extraction}
\end{figure}
